\documentclass[11pt,letterpaper]{article}

\usepackage[hmargin=0.875in,vmargin=1in]{geometry}
\usepackage[T1]{fontenc}
\usepackage{lmodern}
\usepackage{microtype}

\usepackage{amsmath}
\usepackage{amssymb}
\usepackage{graphicx}
\usepackage{booktabs}
\usepackage{multirow}
\usepackage{array}
\usepackage[table]{xcolor}
\usepackage{subcaption}

\usepackage{authblk}

\usepackage[authoryear,round]{natbib}
\renewcommand{\cite}{\citep}

\usepackage[colorlinks=true,allcolors=blue!60!black]{hyperref}
\usepackage[capitalize]{cleveref}  

\makeatletter
\def\arx@stripPos#1{\arx@stripPos@a#1pos=\@nil}
\def\arx@stripPos@a#1pos=#2\@nil{%
  \ifx\relax#2\relax
    \def\arx@placement{#1p}%
  \else
    \arx@stripPos@b#2\@nil
  \fi}
\def\arx@stripPos@b#1pos=\@nil{\def\arx@placement{#1p}}
\AtBeginDocument{%
  \let\arx@orig@xfloat\@xfloat
  \def\@xfloat#1[#2]{%
    \arx@stripPos{#2}%
    \edef\arx@tmp{\noexpand\arx@orig@xfloat{#1}[\arx@placement]}%
    \arx@tmp}%
}
\makeatother

\newcommand{\tblcapwidth}{\footnotesize\setlength{\tabcolsep}{2pt}}

\newcommand{\promptsize}{\tiny}

\title{Joint Image and Segmentation Mask Generation via Layout-Conditioned Diffusion Transformers for Low-Data Segmentation Dataset Augmentation}

\author[1]{Alex Senden}
\author[2]{Robert H. Gulden}
\author[1]{Christopher J. Henry\thanks{Corresponding author: \href{mailto:christopher.henry@umanitoba.ca}{christopher.henry@umanitoba.ca}}}

\affil[1]{Department of Computer Science, University of Manitoba, Winnipeg, Manitoba, Canada}
\affil[2]{Department of Plant Science, University of Manitoba, Winnipeg, Manitoba, Canada}

\date{}

\begin{document}

\maketitle

\begin{abstract}
Training state-of-the-art semantic segmentation models generally requires large quantities of annotated training data. Manually producing segmentation annotations is time-intensive, and the human labor is particularly costly in domains requiring expert knowledge, such as agriculture or manufacturing. To reduce this annotation burden, we propose a novel deep generative augmentation framework that uses spatial layout conditioning to jointly generate synthetic images and their corresponding segmentation masks. Our approach introduces a 
parameter-efficient extension to a pretrained multimodal diffusion transformer architecture through the addition of distinct token processing streams for the segmentation mask and layout condition modalities. We evaluate the proposed approach in low-data scenarios using datasets from agriculture, manufacturing, and generic perception domains. Across all experiments, downstream segmentation models trained using our proposed augmentation method achieve greater mIoU scores than unaugmented baseline models and models trained with two existing 
deep generative augmentation methods. On the agricultural and manufacturing datasets, models trained with our augmentation match or exceed unaugmented models trained with two to 3.4 times as many annotations.
\end{abstract}

\section{Introduction}
\label{sec:intro}

Recent semantic segmentation research has demonstrated high accuracy on large generic benchmarks such as ADE20K \cite{zhou2019semantic} and COCO \cite{caesar_coco-stuff_2018}, which contain approximately 25,000 and 120,000 training images, respectively. Models trained on generic data at this scale are useful for general perception, but are often of limited use to practitioners in specialized domains such as agriculture or manufacturing. Segmentation targets in these domains may be small, rare, visually similar to other classes, and specific to the individual use case, reducing the utility of pretrained models and pre-labeled datasets. Practitioners must often annotate their own data, which is expensive due to both annotation time and the domain expertise needed for accurate labels. Consequently, the primary performance bottleneck is often data annotation rather than data collection or model capacity. Promptable segmentation foundation models such as the Segment Anything family \cite{kirillov_segment_2023, carion_sam_2026} can reduce annotation effort, but may not eliminate the need for domain-specific labels. The original Segment Anything Model (SAM) produces class-agnostic masks and has been shown to perform less reliably in specialized domains such as agriculture, manufacturing, and medical imaging \cite{ji_segment_2024, ma_segment_2024}, motivating adaptation using annotated domain data \cite{ma_segment_2024, wu_medical_2025}. SAM 3 supports segmentation from short concept prompts \cite{carion_sam_2026}, but visually similar, domain-specific classes may be difficult to distinguish through such prompts alone. These models are complementary to our approach: they can accelerate annotation, whereas we aim to improve performance from a fixed annotation budget.
Dataset augmentation is a common approach to mitigate data scarcity and overfitting \cite{alomar_data_2023}. Deep generative augmentation methods generate fully synthetic data samples and can introduce visual features unseen in the training set. 

Existing deep generative methods each lack something low-data practitioners need. Generate-then-segment methods infer masks from the generation process and offer only coarse, text-based control, so they often omit requested objects or produce inaccurate boundaries and class labels \cite{wu_datasetdm_2023, nguyen_dataset_2023}. Annotation-preserving methods align images and masks well, but usually reuse existing annotations, limiting diversity \cite{park_semantic_2019, zhang_adding_2023}. Joint methods produce novel, aligned pairs, but are generally trained on large annotated datasets or without layout control \cite{xu_jodi_2025, long_panoptic_2025}. Most closely related to our work, \citet{caruso_bounding_2026} jointly generate images and masks from class-labeled bounding boxes, but train a diffusion model from scratch on approximately 14,000 annotated images. We instead ask whether a pretrained multimodal diffusion transformer can learn layout-controlled joint generation from only tens to hundreds of annotations.

To this end, we propose a layout-conditioned joint image--segmentation mask generation model for deep generative dataset augmentation in annotation-scarce settings. We implement this approach as a parameter-efficient extension of FLUX.1-dev~\cite{flux2024} that increases the overall parameter count by only 15\%. Additional multimodal diffusion transformer (MMDiT) streams process tokens from layout conditions and the jointly generated segmentation mask. These streams are disabled when the additional modalities are absent, allowing the model to train on both annotated and unannotated samples. Image and mask latents are noised and denoised together under a joint rectified-flow objective. We evaluate on three domains: an unmanned aerial vehicle (UAV)-based agricultural dataset \cite{gomroki_cwrepvit-net_2025}, a wood defect segmentation dataset from the manufacturing domain \cite{kodytek_large-scale_2022}, and the generic PASCAL VOC \cite{everingham2010pascal} dataset. 
We compare against unaugmented training and two generate-then-segment methods suited to low-data settings, DatasetDM \cite{wu_datasetdm_2023} and DatasetDiffusion \cite{nguyen_dataset_2023}.
Downstream segmentation model mean intersection-over-union (mIoU) improves in every low-data split we study relative to both the unaugmented baseline and the comparison methods. The gap is largest in the synthetic-only setting, where prior methods often collapse. On the domain-specific datasets, augmentation with our method matches or exceeds unaugmented models trained with significantly more annotations.

To summarize, this research contributes the following:
\begin{enumerate}
    \item A layout-conditioned method for jointly generating images and segmentation masks that learns from only tens to hundreds of annotated images, supplemented by unannotated images from the same domain.
    \item A parameter-efficient extension of a pretrained MMDiT that adds layout, regional text, and segmentation mask streams through shared frozen weights and stream-specific low-rank adaptation (LoRA) adapters, increasing the total parameter count by only 15\%.
    \item Evidence that spatial conditioning is a key driver of downstream performance: in ablations on the largest split of each dataset, it improves mIoU by 2.9 to 12.2 points over the same joint model conditioned on text alone.
    \item A demonstration of substantial annotation savings in specialized domains: models trained with our augmentation match or exceed unaugmented models trained with 2 to 3.4 times as many annotations on agricultural and manufacturing datasets.
\end{enumerate}

\section{Related Work}
\label{sec:related_work}

\subsection{Diffusion Transformer Models}

Diffusion models dominate image generation due to their high fidelity and robustness to the mode collapse common in generative adversarial networks (GANs) \cite{dhariwal_diffusion_2021, goodfellow2014generative}. Most modern architectures use latent diffusion, denoising in the latent space of a pretrained variational autoencoder (VAE) to reduce computational cost \cite{rombach_high-resolution_2022}. These models increasingly replace U-Net backbones \cite{ho_denoising_2020, rombach_high-resolution_2022} with diffusion transformers (DiTs) \cite{peebles_scalable_2023, esser_scaling_2024, flux2024, flux-2-2025, chen_pixart-_2025, chen_pixart-alpha_2023}. Built on vision transformers \cite{dosovitskiy_image_2021}, DiTs represent the image as a sequence of tokens processed by transformer blocks, improving fidelity, efficiency, and scaling beyond that of U-Net-based models \cite{peebles_scalable_2023, esser_scaling_2024}.

Multimodal diffusion transformers (MMDiTs) \cite{esser_scaling_2024} form the backbone of many state-of-the-art open-weight models \cite{flux2024, flux-2-2025, cai_hidream-i1_2025, wu_qwen-image_2025}. In an MMDiT block, text and image tokens are processed by separate streams, each with its own weights, that interact through joint attention. Each stream \(m \in \{\mathrm{txt}, \mathrm{img}\}\) projects its tokens to queries \(Q^m\), keys \(K^m\), and values \(V^m\), which are concatenated along the token dimension before attention is applied:
\begin{equation}
\begin{gathered}
    Q = \begin{bmatrix} Q^{\mathrm{txt}} \\ Q^{\mathrm{img}} \end{bmatrix}, \quad
    K = \begin{bmatrix} K^{\mathrm{txt}} \\ K^{\mathrm{img}} \end{bmatrix}, \quad
    V = \begin{bmatrix} V^{\mathrm{txt}} \\ V^{\mathrm{img}} \end{bmatrix}, \\
    \mathrm{Attn}(Q, K, V) = \mathrm{softmax}\!\left( \frac{Q K^\top}{\sqrt{d}} \right) V,
\end{gathered}
\label{eq:joint_attention}
\end{equation}
where \(d\) is the key dimension. The output is then split and returned to the corresponding streams. Every token can therefore attend to every other token regardless of modality, and a new modality can be introduced by adding a stream and concatenating its tokens.

Many recent models adopt rectified flow \cite{lipman_flow_2022, liu_flow_2022}, which learns a velocity field that deterministically transports noise to data, enabling high-fidelity generation with few sampling steps. Given a data sample \(x_0 \sim p_{data}\) with condition \(c\), noise \(x_1 \sim \mathcal{N}(0, I)\), and time \(t \in [0, 1]\), training linearly interpolates
\begin{equation}
    x_t = (1-t)x_0 + tx_1.
\end{equation}
A network \(v_\theta\) learns to predict the velocity \(\frac{dx_t}{dt} = x_1 - x_0\) by minimizing
\begin{equation}
    \mathcal{L} = \mathbb{E}_{x_0, x_1, c, t} \left[ \| v_\theta(x_t, t, c) - (x_1 - x_0) \|^2 \right].
\end{equation}
Samples are generated by drawing \(x_1 \sim \mathcal{N}(0, I)\) and integrating the learned velocity from \(t = 1\) to \(t = 0\).

\subsection{Conditional Image Generation}

Conditional generation allows for control of the content of synthesized images. Early diffusion models conditioned on class labels via classifier or classifier-free guidance \cite{dhariwal_diffusion_2021, ho_classifier-free_2022}, whereas modern text-to-image systems achieve open-vocab\-ulary generation using pretrained language models and large-scale image--text datasets \cite{nichol_glide_2022, saharia_photorealistic_2022, radford_learning_2021, schuhmann_laion-5b_2022}. Text-only conditioning is insufficient for granular spatial control, motivating conditioning on image-like inputs such as images and structured dense annotations \cite{zhang_adding_2023, li_gligen_2023, zhao_uni-controlnet_2023, qin_unicontrol_2023, mou_t2i-adapter_2024, tan_ominicontrol_2025, tan_ominicontrol2_2025, zhang_creatidesign_2025}. U-Net methods typically inject these conditions as multi-scale feature maps \cite{zhang_adding_2023, zhao_uni-controlnet_2023, qin_unicontrol_2023}, while DiT methods generally add them to the token stream. OminiControl concatenates image condition tokens with the image sequence \cite{tan_ominicontrol_2025}, and later approaches use modality-specific token streams or embeddings \cite{zhang_creatidesign_2025, li_seg2any_2025, xu_jodi_2025}. MMDiT-based methods introduce text-based region-level control by restricting attention between additional text tokens and specific image regions, referred to as regional text conditioning \cite{zhang_eligen_2025, zhang_creatidesign_2025, li_seg2any_2025}.

\subsection{Dataset Augmentation}

Data augmentation expands a dataset without collecting new samples. Classical methods apply geometric and photometric transformations while preserving labels; segmentation requires consistent transforms on images and masks. Standard techniques include flipping, cropping, scaling, photometric jittering, and elastic deformations \cite{krizhevsky_imagenet_2012, ronneberger_u-net_2015, shorten_survey_2019}, as well as compositional methods such as Cutout, Mixup, and CutMix \cite{devries_improved_2017, zhang_mixup_2018, yun_cutmix_2019, rebuffi_data_2021}. Deep generative augmentation instead models the underlying data distribution, and is more likely to introduce visual characteristics unseen in the training set. Early methods used GANs \cite{goodfellow2014generative, brock_large_2018}, whereas recent methods leverage diffusion models \cite{dhariwal_diffusion_2021, rombach_high-resolution_2022, esser_scaling_2024}.

Existing generative augmentation methods can be grouped by the distribution they model. Joint generation learns \(P(x,y)\) to synthesize image--annotation pairs, first with GANs \cite{bowles_gan_2018} and later with diffusion \cite{xu_jodi_2025, long_panoptic_2025, caruso_bounding_2026}. The Panoptic Diffusion Model \cite{long_panoptic_2025} denoises images in the latent space of a pretrained VAE, but represents annotations as analog bits \cite{chen_analog_2022} in a downsampled pixel space, limiting scalability and annotation resolution. Jodi \cite{xu_jodi_2025} jointly generates images and seven annotation modalities with a single RGB VAE on a Sana backbone \cite{xie_sana_2024}, but struggles to assign correct class labels when many classes are present and requires roughly six GPU-months of training. \citet{caruso_bounding_2026} condition a pixel-space U-Net DDPM on class-labeled bounding boxes to jointly generate images and analog-bit masks, and evaluate on the same wood defect dataset used in this work \cite{kodytek_large-scale_2022}. Their model is trained from scratch without text conditioning on approximately 14,000 annotated images, and inherits the scaling limitations of pixel-space diffusion \cite{rombach_high-resolution_2022}. In contrast, our method performs joint generation in the latent space of a large pretrained MMDiT, combines text with bounding box or scribble layouts, and requires at most 500 annotated images, supplemented by unannotated images from the same domain.

Generate-then-segment methods model the image distribution, \(P(x)\), and infer \(P(y|x)\), as in DatasetGAN, BigDatasetGAN, and DatasetDM \cite{zhang_datasetgan_2021, li_bigdatasetgan_2022, wu_datasetdm_2023}. Some such methods extract \(P(y|x)\) from intermediate generation signals, such as U-Net cross-attention and self-attention maps \cite{wu_diffumask_2023, ma_diffusionseg_2023, nguyen_dataset_2023, tian_diffuse_2024, park_seediff_2025}. DatasetDM \cite{wu_datasetdm_2023} trains a Mask2Former-based perception decoder on multi-scale U-Net features and cross-attention maps using a small set of annotated images, whereas the training-free DatasetDiffusion \cite{nguyen_dataset_2023} approach assigns pixels to classes using self-attention-refined cross-attention maps. 
Both methods were designed around the multi-scale features of a U-Net backbone, so applying them to transformer-based diffusion models requires significant adaptation, although recent work has indeed shown that segmentation masks can also be extracted from MMDiT attention \cite{kim_seg4diff_2025}. Annotation-preserving methods sample from the annotation distribution \(P(y)\) and model \(P(x|y)\), generating multiple images from existing annotations, often through Pix2Pix or SPADE for GANs \cite{isola_image--image_2017, wang_high-resolution_2018, park_semantic_2019} or ControlNet for diffusion \cite{zhang_adding_2023}. These methods achieve strong image--annotation correspondence but cannot produce novel annotations, limiting the diversity of the synthetic dataset.

Overall, each of the three modeling approaches exhibits different strengths and weaknesses. Joint modeling allows the greatest flexibility in the generative process, enabling interactions between images and annotations during generation, but generally requires significant compute to train. Conversely, generate-then-segment approaches often only require small auxiliary networks, or are training-free, but may struggle with cluttered scenes and offer less control over generation. Finally, annotation-preserving augmentations build on the more mature field of spatially conditioned image generation, which offers strong solutions for accurate correspondence between image and annotation, but cannot generate novel annotations, severely limiting the diversity within the synthetic imagery. 
We select DatasetDM \cite{wu_datasetdm_2023} and DatasetDiffusion \cite{nguyen_dataset_2023} as comparisons because both suit low-data settings: the former trains on a small set of annotated images, and the latter requires none.

Generative augmentation has also been studied specifically for agricultural imagery, where annotation requires expert knowledge and public datasets rarely match a practitioner's crops, weeds, or region \cite{lu_generative_2022}. GAN-based approaches typically use Pix2Pix-style models to synthesize 
plant imagery from existing masks, either replacing plants within real images \cite{fawakherji_multi-spectral_2021} or synthesizing entirely new images for existing annotations \cite{cho_enhanced_2024}. More recent work uses diffusion models, such as ControlNet models conditioned on bounding boxes to spatially control the generation of weeds \cite{deng_weed_2025} or subject-driven translation of indoor plant images into field settings \cite{tan_generative_2026}. In contrast to these approaches, our method jointly generates novel images and dense segmentation masks from user-specified layouts.
\section{Methodology}

\subsection{Methods Overview}

We build our proposed method on FLUX.1-dev \cite{flux2024}, an MMDiT model that processes image and text modalities. It was selected because it offers competitive image fidelity compared to other recent 
open-weight image generation models, while requiring substantially fewer parameters than FLUX.2-dev \cite{flux-2-2025}. FLUX.1-dev contains approximately 12B parameters compared with 32B for FLUX.2-dev. FLUX.1-dev is released under a non-commercial license; commercial use requires a separate license from Black Forest Labs. We extend the model for layout conditioning and joint segmentation mask generation. Layout conditions and segmentation masks are optional for individual training samples, whereas images and text conditions are always present. Each training sample is defined as 
\begin{equation}
\begin{gathered}
    x_i = (I_i, T_i, L_i, M_i), \\
    I_i \in I,\;
    T_i \in T,\;
    L_i \in L \cup \{\varnothing\},\;
    M_i \in M \cup \{\varnothing\}.
\end{gathered}
\end{equation}
Here, \(I\), \(T\), \(L\), and \(M\) denote the sets of all possible images, text conditions, layout conditions, and segmentation masks, respectively. The objective of this method is to controllably generate a synthetic dataset
\begin{equation}
    D^* = \{(I^*_i, M^*_i)\}^{N^*}_{i=1},
\end{equation}
of arbitrary size \(N^*\) that, when added to the real dataset
\begin{equation}
    D = \{(I_i, M_i)\}^N_{i=1},
\end{equation}
of size \(N\), improves the performance of a downstream segmentation model. Generation of \(D^*\) is controllable through a set of user-specified text and layout conditions
\begin{equation}
    C = \{(T_i^*, L_i^*)\}^{N^*}_{i=1},
\end{equation}
where each synthetic image--mask pair is sampled according to 
\begin{equation}
    (I^*_i, M^*_i) \sim p(I, M\; |\; T_i^*, L_i^*).
\end{equation}

\begin{figure*}[pos=t]
  \centering
  \includegraphics[width=0.9\linewidth]{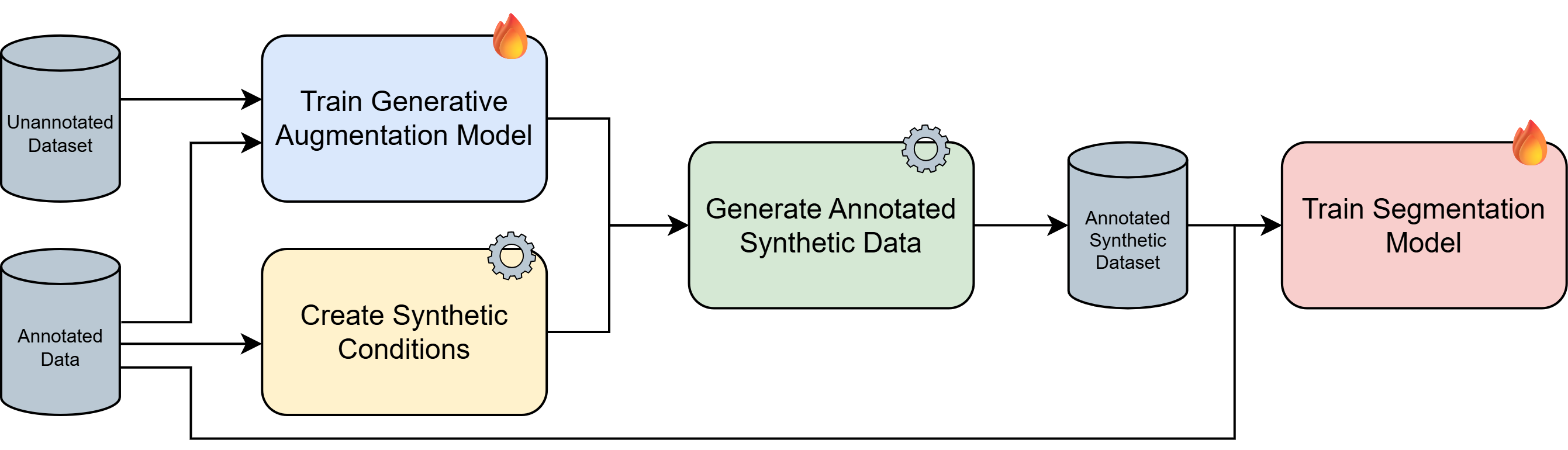}
  \caption{Overview of the proposed augmentation workflow. Annotated and unannotated data train the generative model, and annotated data is used to create synthetic conditions. The trained model generates annotated synthetic data from these conditions, which augments the real annotated dataset for downstream segmentation training. The flame icon denotes model training and the gear icon denotes inference.}
  \label{fig:workflow}
\end{figure*}

By specifying different condition sets \(C\), users can control the distribution of generated datasets to achieve different augmentation goals, such as increasing dataset size while preserving the original distribution or emphasizing underrepresented scenarios. The choice of condition format is domain-dependent. \Cref{fig:workflow} summarizes the overall workflow: annotated and unannotated images train the generative model, annotated data is used to derive synthetic conditions, and the resulting synthetic image--mask pairs augment the real annotated data for downstream segmentation training.

We implement two layout-based conditioning modalities: (1) an image-based layout condition, where a separate conditioning image indicates object locations using the corresponding segmentation mask class colors; and (2) a regional text condition inspired by existing text-based spatial conditioning methods \cite{zhang_eligen_2025, li_seg2any_2025, zhang_creatidesign_2025}, where text tokens corresponding to the object class are added to the token sequence and, during self-attention, are masked from tokens outside the corresponding object region.

\subsection{Condition Preprocessing}

Layout condition preprocessing depends on the selected condition type and dataset domain. For the row-based agricultural Soybean dataset \cite{gomroki_cwrepvit-net_2025}, we use scribble-based conditions \cite{lin_scribblesup_2016, schnell_scribblegen_2024}, while bounding boxes are used for the more amorphous objects in the Wood \cite{kodytek_large-scale_2022} and VOC \cite{everingham2010pascal} datasets. Both are derived from existing segmentation masks by applying morphological operations \cite{gonzalez_digital_2018} to class-wise binary masks; scribbles are generated through iterative erosion, dilation, and skeletonization, while bounding boxes are generated through dilation and contiguous-region extraction. Because many segmentation datasets lack image captions, text conditions must also be generated. We propose the use of a vision--language model (VLM) with any available image metadata to automatically caption images. The VLM is guided by a contextual prompt that injects expert knowledge it may not reliably infer, such as the seeded crop in an agricultural dataset. Contextual prompts may be as coarse or as granular as needed, with different subsets of a dataset receiving different prompts.

\subsection{Synthetic Conditions}

Each generated image is conditioned on an image layout and text prompt, therefore requiring a set of synthetic layout--prompt pairs prior to generation. We propose two methods for generating layout conditions: condition re-use and randomized rule-based generation. Condition re-use augments existing dataset conditions through operations such as cropping and flipping, introducing layout variation while largely preserving relative object sizes, positions, and class frequencies. For text conditions, we propose large language model (LLM)-based prompt randomization, where an LLM rephrases existing prompts without adding or removing objects, producing semantically equivalent but textually diverse conditions. Condition re-use is best suited to datasets in which images contain many objects, and when object arrangements and interactions are varied and complex. In the randomized rule-based approach, a domain expert specifies rules governing object arrangement, from which layouts are generated independently of existing conditions. An LLM then generates text conditions from a prompt template populated with the objects present in the layout, together with randomly selected real captions to encourage consistency in caption style, and is instructed not to introduce additional objects. This approach is best suited to datasets with a moderate number of classes and relatively simple object arrangements that can be adequately described by hand-crafted rules.

\subsection{Encoding and Decoding Additional Modalities}
\label{sec:methods_decoding}

FLUX.1-dev encodes images into the latent space of a pretrained VAE before tokenizing the latent representation into patch embeddings \cite{flux2024}, while text conditions are encoded using a pretrained text embedder. We apply the same image encoding procedure to layout conditions and segmentation masks, and encode regional text tokens using the pretrained text embedder. Regional text tokens are additionally passed through a trainable MLP incorporating a Fourier embedding of the corresponding object region \cite{zhang_creatidesign_2025}. Each object receives its own regional text tokens, including separate instances of the same class. Because FLUX.1-dev uses a VAE with \(8\times\) spatial compression and groups \(2\times2\) latent patches into one token, each image token corresponds to a \(16\times16\)\,px region. Regional text conditioning is therefore coarser than the image-like layout condition, which is specified at pixel precision. The two spatial conditioning mechanisms are complementary; regional text contributes pretrained text--image semantics and the image-based layout conditioning contributes precise spatial information in a representation similar to that of the segmentation mask. Segmentation masks are represented as RGB images rather than class-index masks to maximize the distance between classes in the RGB space used by the pretrained VAE.

As with FLUX.1-dev's text condition tokens, layout and regional text representations are discarded after generation, whereas segmentation tokens must be decoded to produce the final mask. We decode segmentation tokens using the pretrained image VAE and quantize the resulting RGB image to class labels by assigning each pixel to the nearest reference color in the color-to-class mapping under Euclidean distance. To mitigate misclassifications and improve the fidelity of the synthetic dataset, we additionally propose inference-time postprocessing filters. Image filters reject excessively blurry or uniformly over-/underexposed images. For bounding box-conditioned models, segmentation filters require the border of each bounding box to contain some pixels not belonging to the conditioned object class, preventing the model from simply copying the layout condition, and a final filter requires the segmentation within each bounding box to be dominated by either the background or the conditioned object class.

\subsection{Additional Data Streams}

\begin{figure*}[pos=t]
  \centering
  \includegraphics[width=\linewidth]{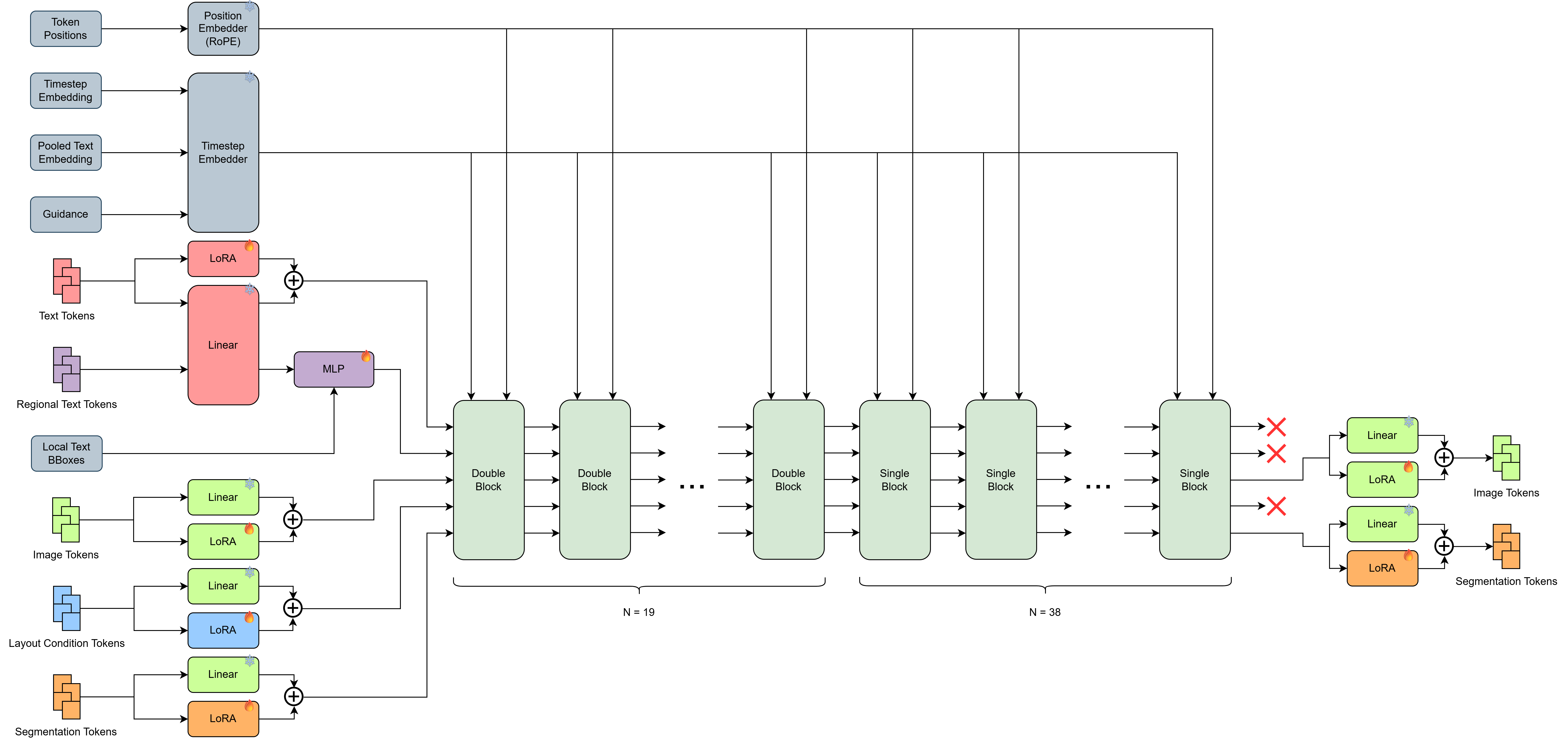}
  \caption{Full proposed architecture built on FLUX.1-dev \cite{flux2024}. Layout condition and segmentation tokens are projected with the pretrained image input projection plus stream-specific LoRA adapters; regional text tokens are projected with the pretrained text projection and a trainable token-wise MLP that incorporates the object bounding box. All tokens pass through 19 modified double blocks and 38 modified single blocks. Text, regional text, and layout tokens are discarded after the final block, while image and segmentation tokens are projected to the output. Frozen weights are indicated by the snowflake icon and trainable weights by the flame icon.}
  \label{fig:full_model}
\end{figure*}

\begin{figure*}[pos=b]
  \centering
  \includegraphics[width=0.85\textwidth]{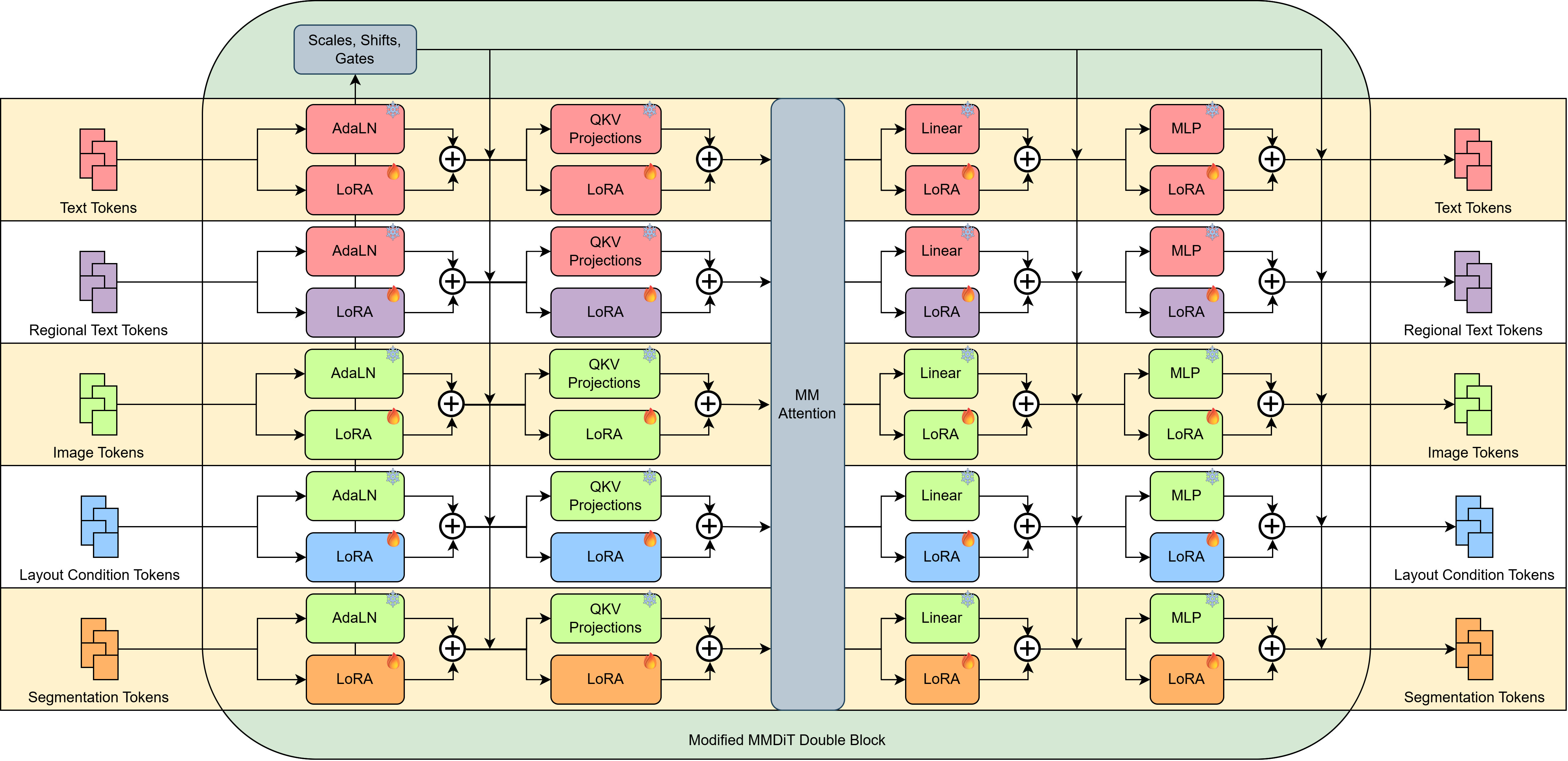}
  \caption{Modified MMDiT double block. Extra streams process layout, mask, and (when used) regional text tokens; tokens of all streams interact only in the multimodal attention layer. Frozen base weights (snowflake icon) are shared with the image or text stream in double blocks and with the unified image--text stream in single blocks; only modality-specific LoRA adapters are trained (flame icon).}
  \label{fig:ddf_double}
\end{figure*}

We extend FLUX.1-dev by assigning each modality a separate processing stream while sharing frozen pretrained weights and adapting each stream with modality-specific LoRA adapters \cite{hu_lora_2021}. FLUX.1-dev consists of 19 MMDiT double blocks followed by 38 single blocks, with linear input and output projections around the block stack, rotary position embeddings \cite{su_roformer_2024}, and a time--text embedding injected into every adaptive layer norm (AdaLN) \cite{flux2024, peebles_scalable_2023}. The full modified architecture is shown in \cref{fig:full_model}. Regular MMDiT double blocks contain separate processing streams for tokens of text and image modalities; these streams only interact in multimodal self-attention blocks \cite{esser_scaling_2024}. We extend this architecture with additional streams for layout conditions, segmentation masks, and regional text conditions (when applicable). Being image-based modalities, the layout and segmentation streams are initialized from the pretrained image stream, whereas the text-based regional text stream is initialized from the pretrained text stream. All base weights are frozen, with trainable LoRA adapters inserted for every linear layer of each stream. The modified double block architecture is illustrated in \cref{fig:ddf_double}. 
Single blocks unify text and image tokens into a single processing stream \cite{flux2024}.
We extend these blocks analogously by creating separate streams for each additional modality, initialized from the pretrained image--text stream. Rather than merging the new modalities into the unified stream, as the single-block design would suggest, we keep them in separate streams. Experimentally, this separation improved the quality of the generated segmentation masks. As with the double blocks, base weights are frozen and each stream receives its own stream-specific LoRA adapters \cite{hu_lora_2021}.

Many LoRA fine-tuning approaches for large transformers adapt only the query, key, and value projections \cite{hu_lora_2021}. Because adding new modalities changes the model's internal representations far more than typical stylistic fine-tuning, we instead place LoRA adapters on every linear layer of each stream: the AdaLN modulation layers, the QKV projections, the attention output projection, and all MLP layers in both double and single blocks, as well as the input and output projections before and after the block stack. As with the single block modification, we experimentally found that this more extensive adaptation improved the quality of the generated segmentation masks.

Similar to the aligned generation case proposed by OminiControl \cite{tan_ominicontrol_2025}, layout condition and segmentation tokens receive the same positional embeddings as image tokens of the same location. Unlike related multi-stream DiT architectures that mask attention between selected modalities \cite{zhang_eligen_2025, zhang_creatidesign_2025, li_seg2any_2025}, we allow unrestricted attention across all modalities as we found their interactions to be beneficial, with the exception of regional text conditions whose design requires attention masking. Layout conditions and segmentation masks are optional for a given sample during training. When a modality is absent, its processing stream and tokens are omitted for that training step, including from the unified self-attention sequence. During training, the layout condition, regional text condition, and segmentation mask are each dropped independently with probability 0.1, in addition to the modalities absent from unannotated samples. Besides regularizing training, this modality dropout enables classifier-free guidance \cite{ho_classifier-free_2022} at inference, where the unconditional branch omits the layout and regional text conditions. The global text stream is never dropped, but in the unconditional branch, its text condition is replaced by a negative prompt.

We use LoRA rather than full-rank fine-tuning to reduce memory requirements and mitigate overfitting on the small datasets targeted by our method. Because pretrained weights are frozen and shared across streams, they are stored only once. A full-rank implementation would more than double FLUX.1-dev from 12B to 30B parameters, whereas rank-128 LoRA increases the model to 13.8B parameters, a 15\% increase over the base model and 54\% fewer parameters than the equivalent full-rank implementation. Only the 1.8B LoRA parameters are trainable, reducing the trainable parameter count by approximately 94\% relative to full-rank fine-tuning. Parameter count can be further decreased by reducing the LoRA rank.

\subsection{Noising and Objective Function}

FLUX.1-dev is a rectified-flow model in which image latents are noised, whereas text conditions are not \cite{flux2024}. We extend this scheme to our additional modalities: segmentation latents are noised, whereas layout condition and regional text tokens are not. Following \citet{esser_scaling_2024}, we draw one time \(t\) per training example from a logit-normal distribution with a schedule shift, rather than from a uniform distribution:
\begin{equation}
    u \sim \mathcal{N}(0, 1), \quad
    \tau = \frac{1}{1 + e^{-u}}, \quad
    t = \frac{s\tau}{1 + (s - 1)\tau},
\label{eq:time_sampling}
\end{equation}
where \(s = 3\) is the shift. The logit-normal distribution concentrates training on intermediate times, where the velocity is hardest to predict, and the shift moves the sampled times toward higher noise levels \cite{esser_scaling_2024}. For an image--segmentation pair \((x^{I}_0, x^{S}_0) \sim p_{data}\), we sample independent Gaussian noise \(x^{I}_1, x^{S}_1 \sim \mathcal{N}(0, I)\) and interpolate both modalities using the same \(t\):
\begin{equation}
    (x^I_t, x^S_t) = (1-t)(x^I_0, x^S_0) + t(x^I_1, x^S_1).
\end{equation}
Let \(c\) denote the text and any layout conditions, and let \(\delta \in \{0, 1\}\) indicate whether a segmentation mask is present. The model jointly predicts the image and segmentation velocities,
\begin{equation}
    (v^I_\theta, v^S_\theta) = v_\theta(x^I_t, x^S_t, t, c),
\end{equation}
and is trained by minimizing
\begin{equation}
\begin{aligned}
    \mathcal{L} = \mathbb{E}\Big[
    & \big\| v^I_\theta - (x^I_1 - x^I_0) \big\|^2 \\
    & + \delta \, \big\| v^S_\theta - (x^S_1 - x^S_0) \big\|^2
    \Big].
\end{aligned}
\end{equation}
When \(\delta = 0\), the segmentation stream is omitted and only the image term remains. If layout conditions are also absent, training reduces to standard LoRA fine-tuning of FLUX.1-dev.

When performing inference with the trained model, we sample both \(x^I_1, x^S_1 \sim \mathcal{N}(0, I)\), and proceed with the standard rectified-flow inference procedure \cite{liu_flow_2022, esser_scaling_2024, flux2024}.
\begin{table*}[pos=b]
    \centering
    \small
    \setlength{\tabcolsep}{2.5pt}
    \begin{tabular}{lcccc}
        \toprule
        Dataset & Classes & Image size & Annotated (train) & Total (train) \\
        \midrule
        Soybean \cite{gomroki_cwrepvit-net_2025}  & 4 + BG  & $512\times512$ & 86, 50, 25          & 4,579 \\
        \cellcolor{gray!10}Wood \cite{kodytek_large-scale_2022} & \cellcolor{gray!10}9 + BG & \cellcolor{gray!10}$688\times256$ & \cellcolor{gray!10}500, 250, 100, 50 & \cellcolor{gray!10}5,000 \\
        VOC \cite{everingham2010pascal}           & 20 + BG & $512\times512$ & 500, 250, 100, 50   & 5,000 \\
        \bottomrule
    \end{tabular}
    \caption{Summary of the experimental datasets. Annotated counts define the individual low-data settings; the total includes unannotated images, which are used only to train the generative model. Annotated training images are further split 90/10 into training and validation partitions. BG: background.}
    \label{tab:datasets}
\end{table*}

\section{Experimental Setting}

We evaluated the proposed method on agricultural, manufacturing, and generic perception datasets, summarized in \cref{tab:datasets}. The Soybean dataset \cite{gomroki_cwrepvit-net_2025} is a UAV-based crop and weed segmentation dataset containing four object classes: 
soybean (\textit{Glycine max} (L.) Merr.), volunteer canola (\textit{Brassica napus} L.), grassy weeds/volunteer wheat (\textit{Triticum aestivum} L.), and broadleaf weeds, as well as a background class consisting primarily of soil. Volunteer canola and wheat act as surrogate weeds; volunteer wheat and naturally occurring grassy weeds were merged into a single class. Orthomosaics from three consecutive flight dates yielded 4,588 non-overlapping \(512\times512\)\,px tiles, of which 95 tiles were from a region annotated by a weed science expert \cite{gomroki_cwrepvit-net_2025}. These annotated tiles were split 90/10 into train/test sets. Although the test set contains only 9 tiles, each densely annotated tile covers many plants of every class due to the comparatively high resolution for this domain, resulting in approximately 2.4 million labeled test pixels. The 86 training annotations were used to form Soybean-86, Soybean-50, and Soybean-25 using 86, 50, and 25 annotations, respectively, in addition to all unannotated tiles.

The Wood dataset \cite{kodytek_large-scale_2022} contains 20,275 \(2800\times1024\)\,px wood plank images with 10 defect classes and a background class. Images were resized and center-cropped to \(688\times256\)\,px since FLUX.1-dev requires image dimensions to be divisible by 16. We omitted the ``Overgrown'' class, which occurs in fewer than 0.1\% of images and occupies only a few pixels, leaving 9 object classes, such as live knots, dead knots, missing knots, and cracks. Training used 500, 250, 100, or 50 annotated samples along with 4,500 unannotated images, forming the Wood-500, Wood-250, Wood-100, and Wood-50 datasets, respectively. The test set contains 2,500 images. 

The VOC dataset \cite{everingham2010pascal} contains common objects such as humans, cars, dogs, and trains, totaling 20 object classes and a background class. Images were resized so that the shorter side is 512\,px and center-cropped to \(512\times512\)\,px. As with Wood, we used 500, 250, 100, and 50 annotated samples drawn from the original segmentation training split and 4,500 unannotated images from the remaining VOC images to form four datasets: VOC-500, VOC-250, VOC-100, and VOC-50, along with a common 1,000-image test set drawn from the original VOC validation split. For all three datasets, smaller settings are nested subsets of larger ones, and every annotated training and test set contains at least one instance of every class.

The Soybean and Wood experiments serve as realistic domain-specific case studies, while VOC tests generalization beyond these more homogeneous domains. For all datasets, the training set was split 90/10 into train/validation, and the same partitions were used for both the generative and downstream models. Qwen3.5-9B \cite{qwen3.5} was used for captioning, prompt randomization, and generating text conditions for synthetic layouts. Soybean and Wood used rule-based layout generators. For Soybean, the main crop, interspersed volunteer crop, number of rows, and number of weeds were sampled from ranges observed in the real data; rows were drawn with small imperfections such as slight curvature and discontinuities, and weeds that intersect a row were relocated. For Wood, the number and classes of defects were sampled and placed randomly with limited overlap. VOC used the condition re-use strategy since the distribution of and interactions between objects are more complex. None of the settings used neural architectures for layout condition generation.

Generative models were trained independently on each setting with LoRA rank 128 \cite{hu_lora_2021}, the smallest rank that achieved the lowest validation loss. We used the AdamW optimizer \cite{loshchilov_decoupled_2018} with learning rate \(10^{-4}\), a 5,000-sample linear warmup \cite{kalra_why_2024}, and batch size 2 per GPU on 4$\times$ NVIDIA H100 GPUs (effective batch size 8). LoRA dropout was set to 0.1. Soybean-86 was trained for 50,000 samples, Soybean-50/25 for 25,000, and all other settings for 100,000. Training took 2.5 hours per 25,000 samples. Synthetic samples were generated with 28 rectified-flow sampling steps and classifier-free guidance \cite{ho_classifier-free_2022} with guidance scales of 2.5, 3, and 4 for Soybean, Wood, and VOC, respectively.

The downstream model was Mask2Former \cite{cheng_masked-attention_2022} with a Swin-T backbone \cite{liu_swin_2021}. For Soybean and Wood, downstream models were trained from random initialization. To increase downstream training speed, VOC used Mask2Former with a Swin backbone pretrained on Cityscapes \cite{cordts_cityscapes_2016}. Downstream training used the AdamW optimizer \cite{loshchilov_decoupled_2018}, learning rate \(10^{-4}\), and batch size 8. A weighted sampler mixed real and synthetic images at experimentally chosen real/synthetic ratios: Soybean used $0.1/0.9$, Wood used $0.4/0.6$, and VOC used $0.3/0.7$. These ratios helped prevent synthetic data from entirely dominating the training distribution. Training stopped when validation loss did not decrease for 5 consecutive 500-step periods. We evaluated downstream models on the held-out test set using mean intersection-over-union (mIoU), the unweighted mean of per-class IoU over all classes, including the background class.

We compared against DatasetDM \cite{wu_datasetdm_2023} and DatasetDiffusion \cite{nguyen_dataset_2023}.
We used their original U-Net-based Stable Diffusion implementations \cite{rombach_high-resolution_2022} rather than adapting them to FLUX.1-dev because their design is tightly coupled with the underlying U-Net architecture and cannot easily be transferred to a transformer-based backbone without significant redesign. The comparisons therefore reflect differences in both the augmentation method and the generative backbone. For Soybean and Wood, the Stable Diffusion model was first fine-tuned on the entire training set, as suggested by \citet{wu_datasetdm_2023}. Because DatasetDM proved highly sensitive to class imbalance, it was trained using a class-balanced training sampler.

\section{Results}

\subsection{Qualitative Observations}
\label{sec:results_qualitative}

\begin{figure*}[pos=b]
\centering

\newcommand{\imgcell}[1]{%
\begin{minipage}[t][0.175\textwidth][t]{0.175\textwidth}
    \includegraphics[
        width=\linewidth,
        height=\linewidth
    ]{#1}
\end{minipage}
}

\newcommand{\woodimgcell}[1]{%
\begin{minipage}[t][0.175\textwidth][t]{0.175\textwidth}
    \includegraphics[
        width=\linewidth,
        height=0.3721\linewidth
    ]{#1}
\end{minipage}
}

\newcommand{\textcell}[1]{%
    \centering
    \promptsize 
    #1
}

\begin{tabular}{m{0.175\textwidth} @{\hspace{4mm}} m{0.175\textwidth} m{0.175\textwidth} m{0.175\textwidth} m{0.175\textwidth}}

\multicolumn{1}{c}{\small \textbf{Conditions}} &
\multicolumn{1}{c}{\small \textbf{Ours}} &
\multicolumn{1}{c}{\small \textbf{Ours (ablated)}} &
\multicolumn{1}{c}{\small \textbf{DatasetDM}} &
\multicolumn{1}{c}{\small \textbf{DatasetDiffusion}}
\\[2pt]

\textcell{
Rows of young soybean plants intermingle with stands of wheat across a cultivated field, interspersed with numerous patches of both grassy and broadleaf weeds.
}
&
\imgcell{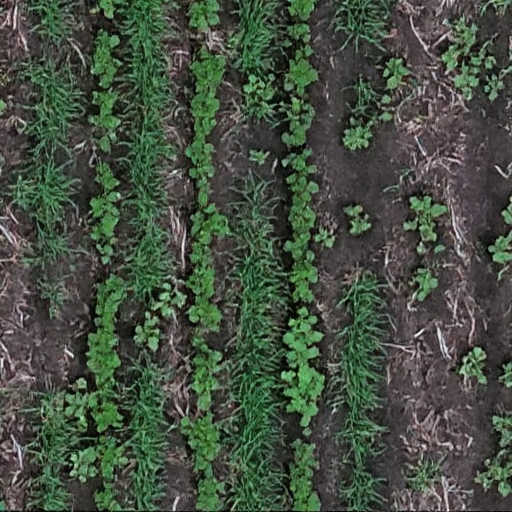}
&
\imgcell{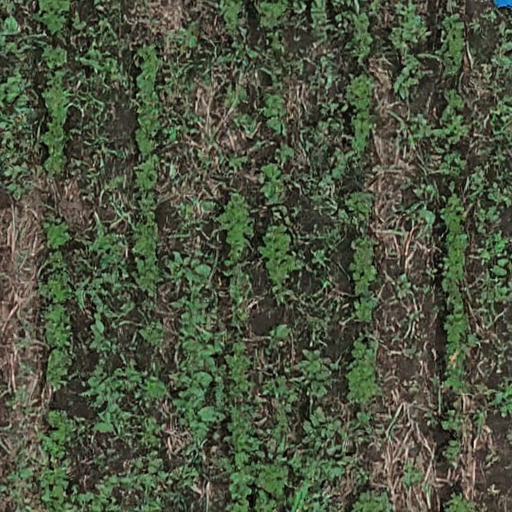}
&
\imgcell{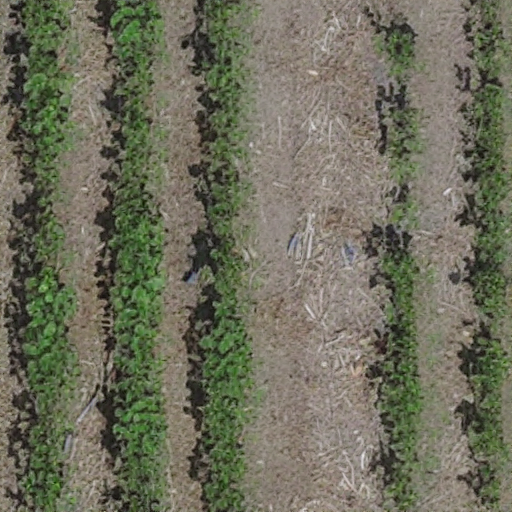}
&
\imgcell{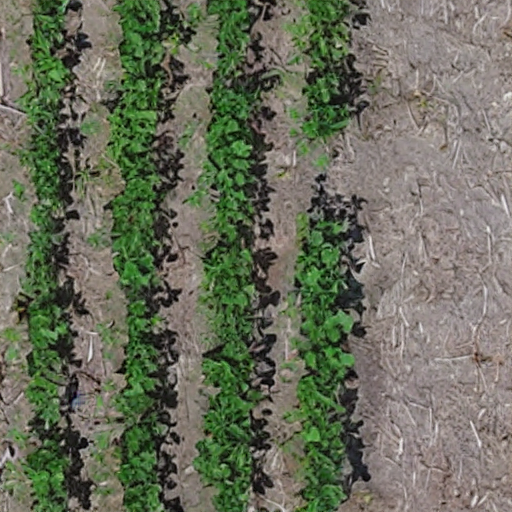}
\\[2pt]


\imgcell{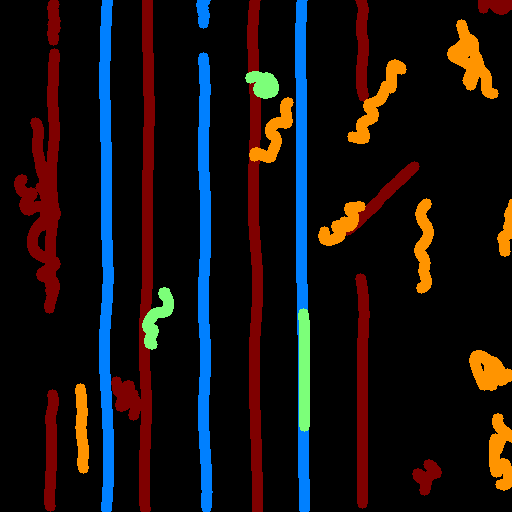}
&
\imgcell{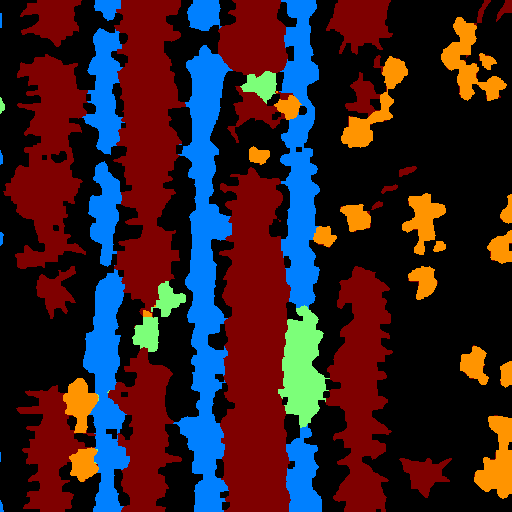}
&
\imgcell{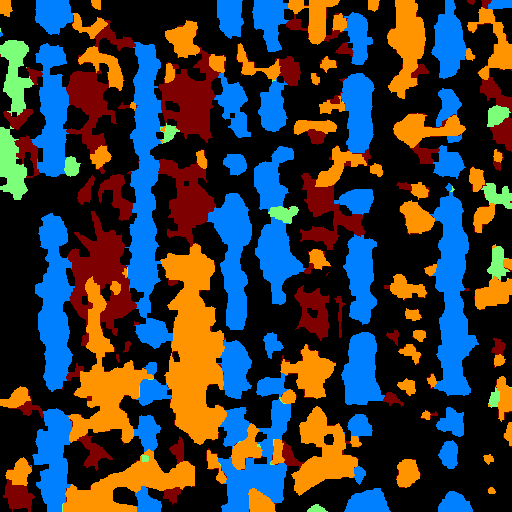}
&
\imgcell{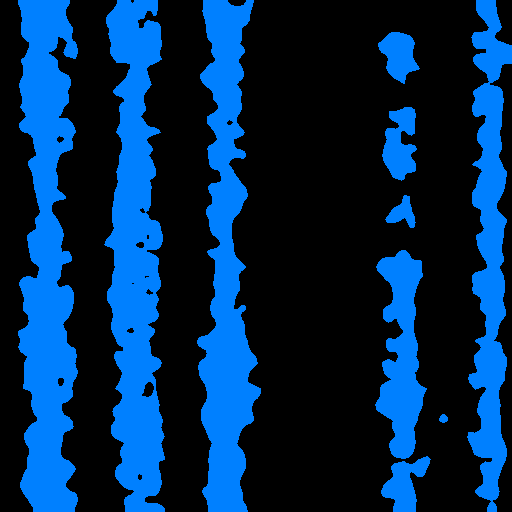}
&
\imgcell{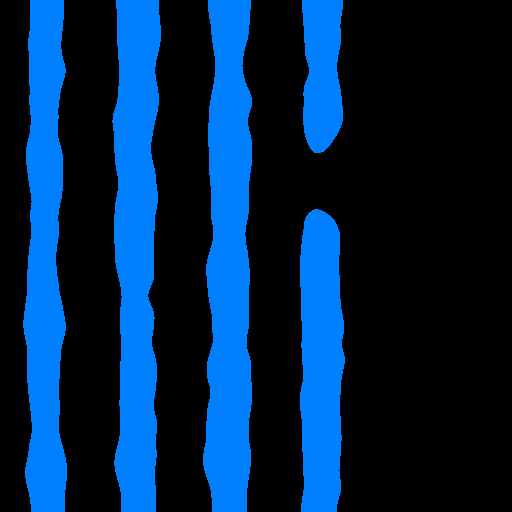}
\\[42pt]

\textcell{
The image displays a wooden board featuring two distinct live knots accompanied by a visible crack.
}
&
\woodimgcell{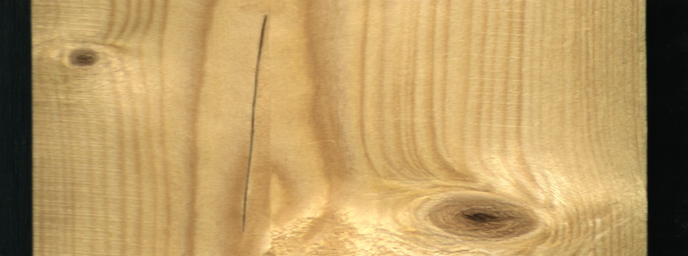}
&
\woodimgcell{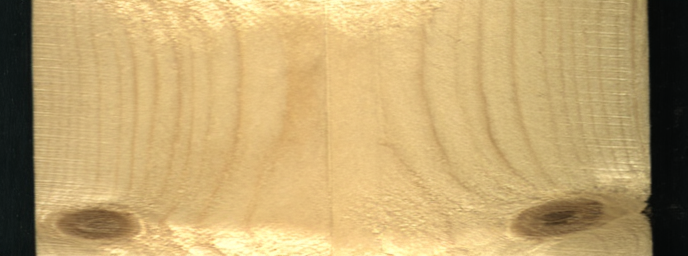}
&
\woodimgcell{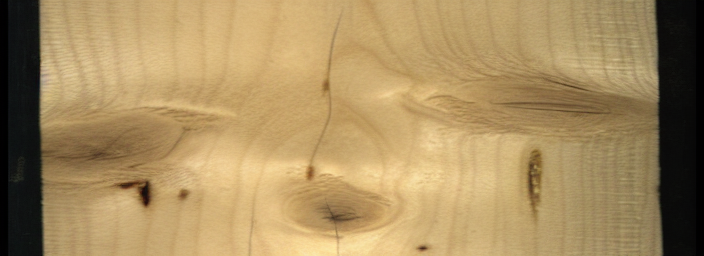}
&
\woodimgcell{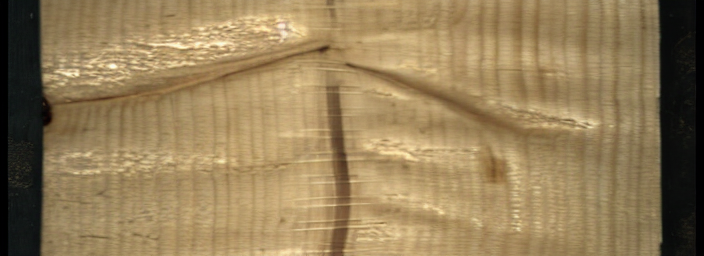}
\\[-42pt]


\woodimgcell{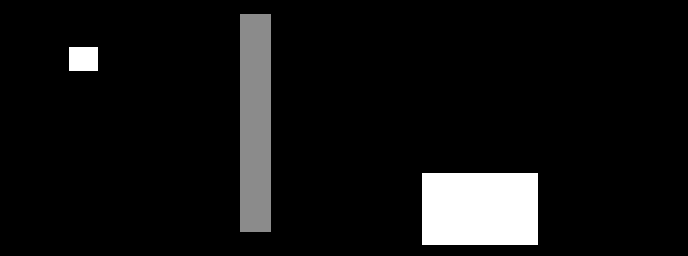}
&
\woodimgcell{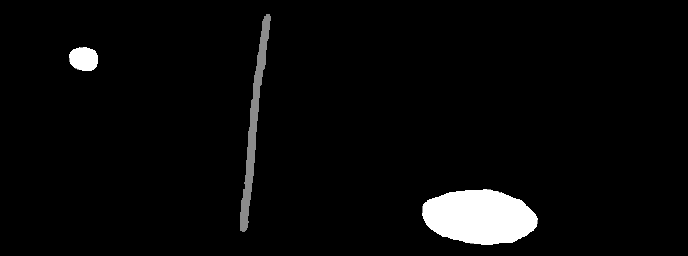}
&
\woodimgcell{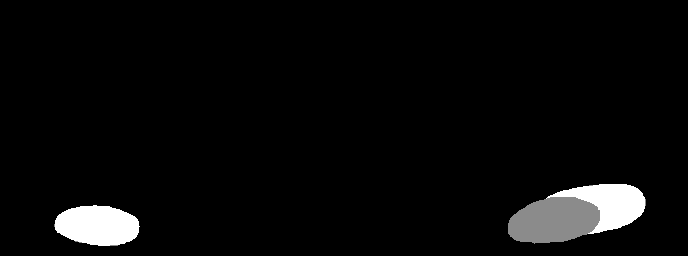}
&
\woodimgcell{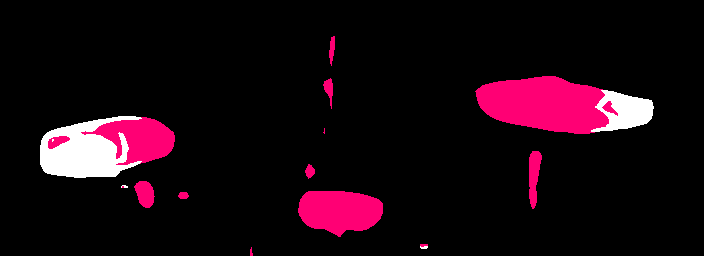}
&
\woodimgcell{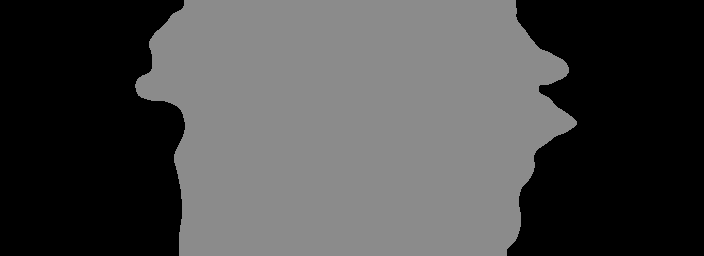}
\\[-42pt]

\textcell{
A black-and-white French Bulldog and a gray-and-white cat with yellow eyes lie together on a red surface.
}
&
\imgcell{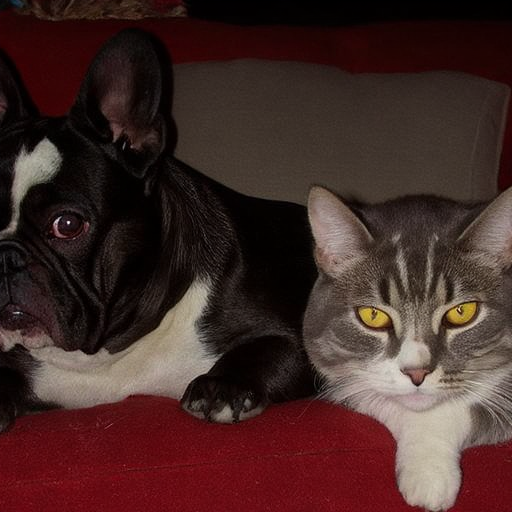}
&
\imgcell{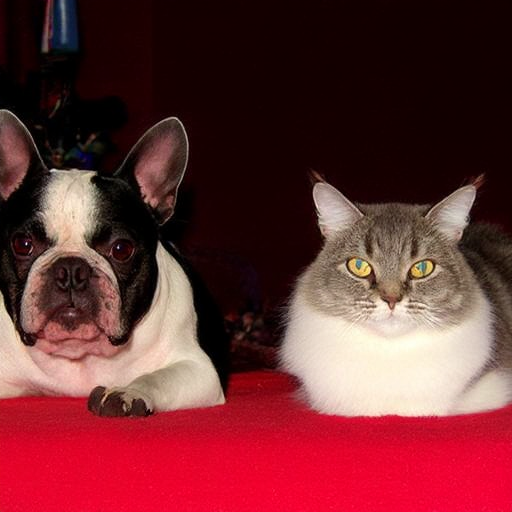}
&
\imgcell{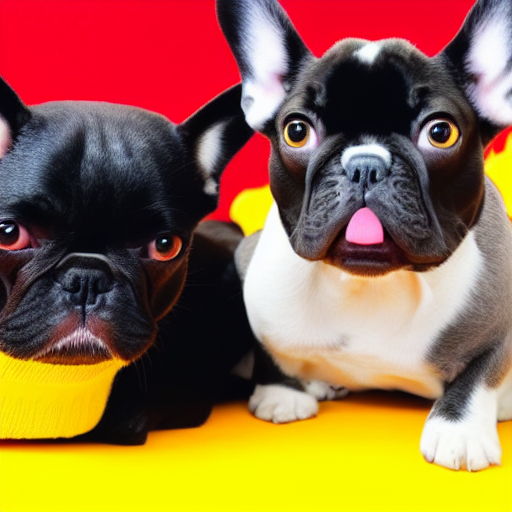}
&
\imgcell{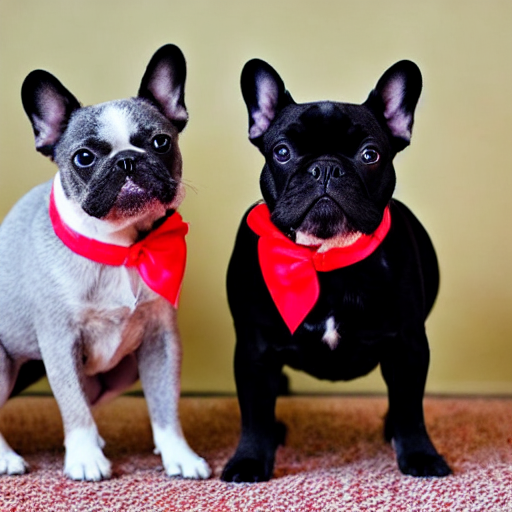}
\\[2pt]


\imgcell{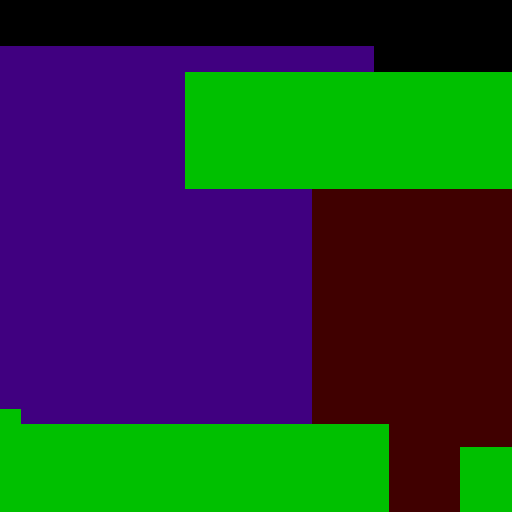}
&
\imgcell{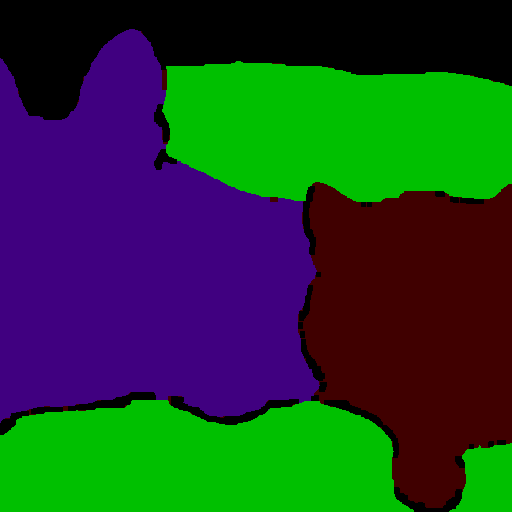}
&
\imgcell{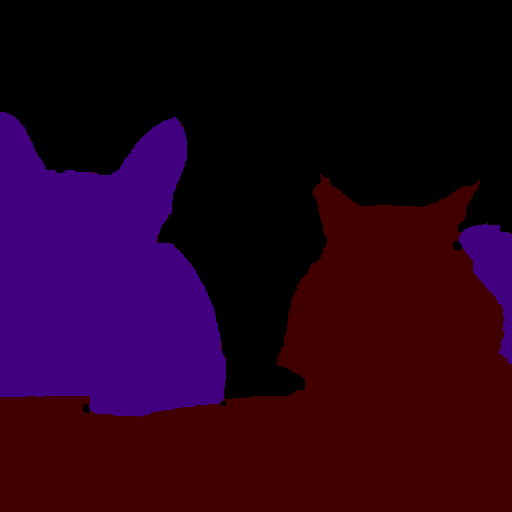}
&
\imgcell{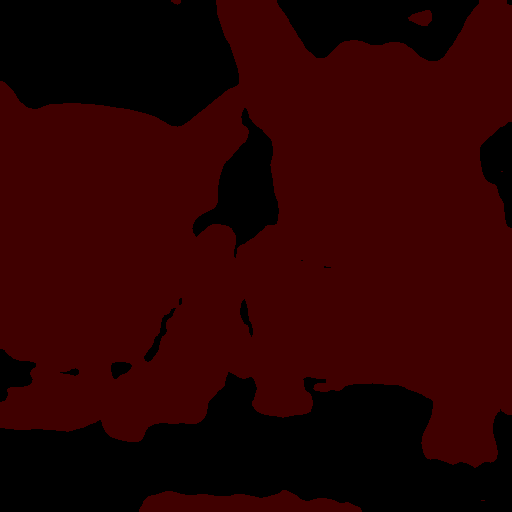}
&
\imgcell{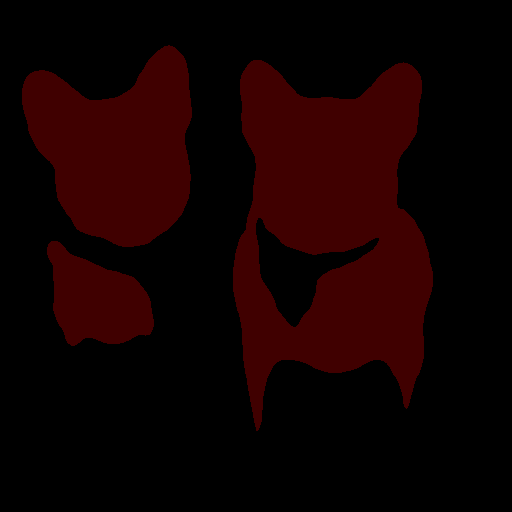}
\\

\end{tabular}

\caption{Examples of synthetic images and segmentation masks, along with corresponding conditions, for Soybean-86 (top), Wood-500 (middle), and VOC-500 (bottom), generated by our proposed model, an ablation of our proposed model without any layout conditioning, DatasetDM \cite{wu_datasetdm_2023}, and DatasetDiffusion \cite{nguyen_dataset_2023}. In each block, the left column shows the text prompt (top) and layout condition (bottom), and each generated image is shown above its segmentation mask. DatasetDM and DatasetDiffusion do not accept layout conditions and receive only the text prompt. Mask colors: background is black for all datasets; Soybean: soybean (blue), canola (green), wheat/grassy weeds (red), and broadleaf weeds (orange); Wood: live knot (white), crack (gray), and knot with crack (magenta); VOC: dog (purple), cat (maroon), and sofa (green).}
\label{fig:model_comparison}

\end{figure*}

\Cref{fig:model_comparison} shows selected synthetic samples for each dataset. The proposed method exhibits a strong correspondence between the classes and locations of generated objects and those specified by the conditions. DatasetDM \cite{wu_datasetdm_2023} and DatasetDiffusion \cite{nguyen_dataset_2023} were often unable to generate the requested objects. 
Our fully ablated model shares this failure despite using the same backbone as the proposed method (\cref{fig:model_comparison}), indicating that the lack of layout conditioning is a major factor. The proposed method also produced fewer artifacts commonly associated with synthetic imagery, such as an airbrushed appearance or increased homogeneity among generated objects. 
We hypothesize that this is largely due to the more powerful backbone enabled by the transformer architecture.

DatasetDiffusion \cite{nguyen_dataset_2023} struggles to generate precise object boundaries, and both comparison methods often misclassify objects across all three datasets. In contrast, the proposed method qualitatively predicts tight object boundaries and generally produces correct class labels. DatasetDM's misclassifications follow the training class distribution: on Soybean it rarely labels plants as the underrepresented broadleaf weed class, and on VOC, most generated objects are labeled as the dominant ``person'' class, even though it is trained with a class-balancing sampler. We hypothesize that these deficits are largely due to fragility to class imbalance for DatasetDM \cite{wu_datasetdm_2023}, a lack of model capacity when inferring segmentation masks in DatasetDiffusion \cite{nguyen_dataset_2023}, and, for both methods, the lack of bidirectional communication between the image and segmentation mask generative processes. In the proposed method, this communication may improve both the realization of the correct class in the image and its corresponding classification in the segmentation mask. 
Our ablations indicate that layout conditioning is central to the gains of the proposed method (\cref{sec:ablation}).


\begin{table*}[pos=t]
    \centering
    \small
    \setlength{\tabcolsep}{3pt}
    \begin{tabular}{lccccc}
    \toprule
    Dataset & \#Real & None & DatasetDiff. & DatasetDM & Ours \\
    \midrule
    \multirow{3}{*}{Soybean \cite{gomroki_cwrepvit-net_2025}}
     & 86 & $63.0{\pm}0.7$ & $64.6{\pm}3.0$ & $68.9{\pm}1.7$ & $\mathbf{71.5{\pm}1.2}$ \\
     & \cellcolor{gray!10}50 & \cellcolor{gray!10}$59.7{\pm}0.9$ & \cellcolor{gray!10}$58.5{\pm}16.4$ & \cellcolor{gray!10}$66.5{\pm}0.9$ & \cellcolor{gray!10}$\mathbf{70.1{\pm}0.6}$ \\
     & 25 & $54.7{\pm}1.0$ & $55.9{\pm}11.5$ & $62.0{\pm}1.4$ & $\mathbf{65.4{\pm}0.7}$ \\
    \midrule
    \multirow{4}{*}{Wood \cite{kodytek_large-scale_2022}}
     & \cellcolor{gray!10}500 & \cellcolor{gray!10}$34.5{\pm}2.1$ & \cellcolor{gray!10}$26.1{\pm}3.6$ & \cellcolor{gray!10}$35.4{\pm}1.1$ & \cellcolor{gray!10}$\mathbf{38.9{\pm}1.2}$ \\
     & 250 & $30.3{\pm}1.0$ & $23.7{\pm}3.1$ & $31.9{\pm}2.6$ & $\mathbf{36.5{\pm}0.8}$ \\
     & \cellcolor{gray!10}100 & \cellcolor{gray!10}$24.2{\pm}1.2$ & \cellcolor{gray!10}$18.3{\pm}0.8$ & \cellcolor{gray!10}$28.3{\pm}1.2$ & \cellcolor{gray!10}$\mathbf{31.0{\pm}1.3}$ \\
     & 50 & $21.5{\pm}0.9$ & $18.8{\pm}1.8$ & $24.8{\pm}1.9$ & $\mathbf{28.9{\pm}1.4}$ \\
    \midrule
    \multirow{4}{*}{VOC \cite{everingham2010pascal}}
     & \cellcolor{gray!10}500 & \cellcolor{gray!10}$42.0{\pm}4.6$ & \cellcolor{gray!10}$4.2{\pm}0.9$ & \cellcolor{gray!10}$35.3{\pm}3.0$ & \cellcolor{gray!10}$\mathbf{48.0{\pm}1.3}$ \\
     & 250 & $37.6{\pm}1.8$ & $6.3{\pm}1.9$ & $26.5{\pm}4.6$ & $\mathbf{39.2{\pm}2.0}$ \\
     & \cellcolor{gray!10}100 & \cellcolor{gray!10}$29.3{\pm}2.7$ & \cellcolor{gray!10}$6.8{\pm}3.3$ & \cellcolor{gray!10}$19.5{\pm}5.1$ & \cellcolor{gray!10}$\mathbf{32.5{\pm}3.7}$ \\
     & 50 & $19.1{\pm}1.8$ & $9.1{\pm}2.8$ & $16.6{\pm}2.3$ & $\mathbf{22.1{\pm}2.5}$ \\
    \bottomrule
    \end{tabular}
    \caption{Downstream mIoU (mean$\pm$std.\ over five seeds) using \#Real annotated images plus 20,000 synthetic images from each method. None uses real data only. Best results are in bold.}
    \label{tab:main}
\end{table*}

\begin{figure*}[pos=b]
  \centering
  \includegraphics[width=0.9\textwidth]{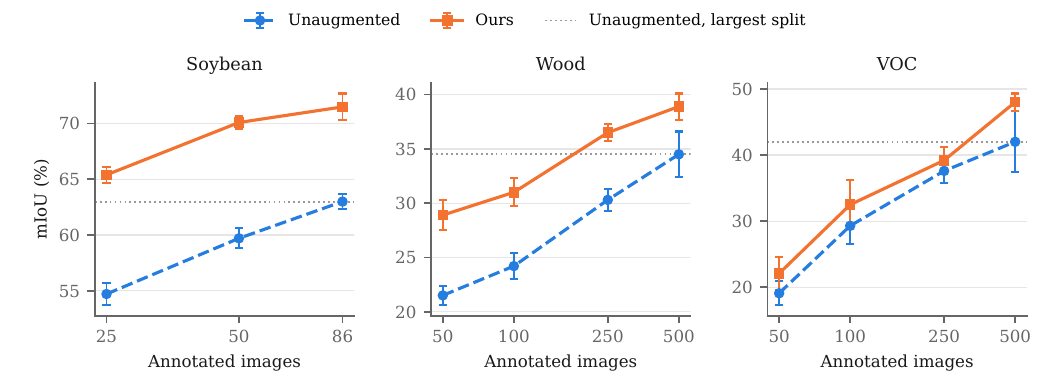}
  \caption{Downstream mIoU versus the number of annotated training images, with and without augmentation by the proposed method. Points show the mean over five seeds and error bars the standard deviation. The dotted line marks unaugmented training on the largest split. On Soybean and Wood, augmented models trained on smaller splits exceed it.}
  \label{fig:savings}
\end{figure*}

\subsection{Downstream Performance}
\label{sec:results_downstream}



To account for training variability, we train each downstream model five times and report the mean and standard deviation of mIoU, comparing methods with two-sided Welch's $t$-tests without correction for multiple comparisons. The proposed method achieves the highest mean mIoU in every setting (\cref{tab:main}) and significantly outperforms DatasetDM in all of them ($p < 0.05$). The largest gains over unaugmented training occur on the domain-specific Soybean and Wood datasets ($8.5$--$10.7$ and $4.4$--$7.4$ mIoU points, respectively; $p < 0.01$ in every setting), and they grow as the number of annotations decreases. Gains on VOC are smaller ($1.6$--$6.0$ points) and statistically significant only for VOC-500 ($p = 0.04$). We hypothesize that the larger domain-specific gains arise partly from the rule-based layout generators: the regular spatial structure of Soybean and Wood makes expert-defined rules simple to specify, allowing more layout variation than the condition re-use strategy used for VOC.

In the domain-specific datasets, augmentation also compensates for a substantial amount of missing annotations (\cref{fig:savings}). Soybean-25 with our augmentation ($65.4$) exceeds the unaugmented Soybean-86 baseline ($63.0$), using $3.4\times$ fewer annotations. 
On Wood, every augmented setting matches or exceeds the unaugmented baseline of the next-larger setting: Wood-250 ($36.5$ vs.\ $34.5$ for Wood-500), Wood-100 ($31.0$ vs.\ $30.3$ for Wood-250), and Wood-50 ($28.9$ vs.\ $24.2$ for Wood-100), corresponding to $2$--$2.5\times$ fewer annotations. This does not hold for VOC, where, for example, VOC-100 with augmentation ($32.5$) remains below the unaugmented VOC-250 baseline ($37.6$). Since annotation cost is the primary bottleneck in specialized domains, these annotation savings are the most practically relevant outcome of the proposed method.

\begin{table}[!t]
    \centering
    \small
    \setlength{\tabcolsep}{2.5pt}
    \begin{tabular}{clcccccc}
    \multicolumn{8}{c}{\textbf{Soybean} \cite{gomroki_cwrepvit-net_2025}} \\
    \toprule
    \#Real & Augmentation & mIoU & Bkg. & Soy. & Can. & Grass & Leafy \\
    \midrule
    \multirow{4}{*}{86}
     & None (baseline) & $63.0$ & $83.0$ & $79.9$ & $64.0$ & $61.5$ & $26.7$ \\
     & \cellcolor{gray!10}DatasetDiff. & \cellcolor{gray!10}$64.6$ & \cellcolor{gray!10}$83.0$ & \cellcolor{gray!10}$80.3$ & \cellcolor{gray!10}$63.8$ & \cellcolor{gray!10}$63.1$ & \cellcolor{gray!10}$32.8$ \\
     & DatasetDM       & $68.9$ & $85.0$ & $82.6$ & $66.9$ & $69.2$ & $40.6$ \\
     & \cellcolor{gray!10}Ours & \cellcolor{gray!10}$\mathbf{71.5}$ & \cellcolor{gray!10}$\mathbf{86.0}$ & \cellcolor{gray!10}$\mathbf{83.9}$ & \cellcolor{gray!10}$\mathbf{68.2}$ & \cellcolor{gray!10}$\mathbf{73.2}$ & \cellcolor{gray!10}$\mathbf{46.3}$ \\
    \midrule
    \multirow{4}{*}{50}
     & None (baseline) & $59.7$ & $81.5$ & $77.9$ & $61.2$ & $56.4$ & $21.7$ \\
     & \cellcolor{gray!10}DatasetDiff. & \cellcolor{gray!10}$58.5$ & \cellcolor{gray!10}$81.7$ & \cellcolor{gray!10}$74.5$ & \cellcolor{gray!10}$55.6$ & \cellcolor{gray!10}$54.6$ & \cellcolor{gray!10}$26.3$ \\
     & DatasetDM       & $66.5$ & $83.8$ & $81.4$ & $66.4$ & $67.2$ & $33.6$ \\
     & \cellcolor{gray!10}Ours & \cellcolor{gray!10}$\mathbf{70.1}$ & \cellcolor{gray!10}$\mathbf{85.0}$ & \cellcolor{gray!10}$\mathbf{82.7}$ & \cellcolor{gray!10}$\mathbf{69.1}$ & \cellcolor{gray!10}$\mathbf{70.3}$ & \cellcolor{gray!10}$\mathbf{43.2}$ \\
    \midrule
    \multirow{4}{*}{25}
     & None (baseline) & $54.7$ & $79.9$ & $73.8$ & $58.4$ & $47.3$ & $14.3$ \\
     & \cellcolor{gray!10}DatasetDiff. & \cellcolor{gray!10}$55.9$ & \cellcolor{gray!10}$80.0$ & \cellcolor{gray!10}$75.1$ & \cellcolor{gray!10}$56.8$ & \cellcolor{gray!10}$48.5$ & \cellcolor{gray!10}$19.1$ \\
     & DatasetDM       & $62.0$ & $82.5$ & $79.6$ & $62.5$ & $63.2$ & $22.3$ \\
     & \cellcolor{gray!10}Ours & \cellcolor{gray!10}$\mathbf{65.4}$ & \cellcolor{gray!10}$\mathbf{83.3}$ & \cellcolor{gray!10}$\mathbf{80.1}$ & \cellcolor{gray!10}$\mathbf{64.9}$ & \cellcolor{gray!10}$\mathbf{65.0}$ & \cellcolor{gray!10}$\mathbf{33.6}$ \\
    \bottomrule
    \end{tabular}
    \caption{Per-class IoU on Soybean for background (Bkg.), soybean (Soy.), canola (Can.), wheat/grassy weeds (Grass), and broadleaf weeds (Leafy), with 20,000 synthetic images. mIoU is averaged over all classes and matches \cref{tab:main}. Mean over five seeds; best results in bold.}
    \label{tab:per_class_soybean}
\end{table}

\begin{table*}[pos=t]
    \centering
    \small
    \setlength{\tabcolsep}{3pt}
    \begin{minipage}[t]{0.48\textwidth}
    \centering
    \tblcapwidth
    \begin{tabular}{clccccc}
    \multicolumn{7}{c}{\textbf{VOC} \cite{everingham2010pascal}} \\
    \toprule
    \#Real & Augmentation & mIoU & Bkg. & Bicycle & Car & Person \\
    \midrule
    \multirow{4}{*}{500}
     & None (baseline)   & $42.0$ & $86.7$ & $24.6$ & $53.7$ & $63.1$ \\
     & \cellcolor{gray!10}DatasetDiff. & \cellcolor{gray!10}$4.2$ & \cellcolor{gray!10}$72.8$ & \cellcolor{gray!10}$0.0$ & \cellcolor{gray!10}$0.0$ & \cellcolor{gray!10}$11.0$ \\
     & DatasetDM         & $35.3$ & $86.4$ & $28.4$ & $40.6$ & $63.4$ \\
     & \cellcolor{gray!10}Ours & \cellcolor{gray!10}$\mathbf{48.0}$ & \cellcolor{gray!10}$\mathbf{87.4}$ & \cellcolor{gray!10}$\mathbf{32.5}$ & \cellcolor{gray!10}$\mathbf{59.9}$ & \cellcolor{gray!10}$\mathbf{69.1}$ \\
    \midrule
    \multirow{4}{*}{250}
     & None (baseline)   & $37.6$ & $84.6$ & $24.7$ & $48.8$ & $58.1$ \\
     & \cellcolor{gray!10}DatasetDiff. & \cellcolor{gray!10}$6.3$ & \cellcolor{gray!10}$76.2$ & \cellcolor{gray!10}$0.0$ & \cellcolor{gray!10}$0.0$ & \cellcolor{gray!10}$18.1$ \\
     & DatasetDM         & $26.5$ & $84.4$ & $20.7$ & $24.9$ & $52.3$ \\
     & \cellcolor{gray!10}Ours & \cellcolor{gray!10}$\mathbf{39.2}$ & \cellcolor{gray!10}$\mathbf{85.8}$ & \cellcolor{gray!10}$\mathbf{33.5}$ & \cellcolor{gray!10}$\mathbf{53.1}$ & \cellcolor{gray!10}$\mathbf{60.9}$ \\
    \midrule
    \multirow{4}{*}{100}
     & None (baseline)   & $29.3$ & $82.5$ & $22.0$ & $\mathbf{38.7}$ & $51.5$ \\
     & \cellcolor{gray!10}DatasetDiff. & \cellcolor{gray!10}$6.8$ & \cellcolor{gray!10}$76.5$ & \cellcolor{gray!10}$0.7$ & \cellcolor{gray!10}$0.0$ & \cellcolor{gray!10}$14.0$ \\
     & DatasetDM         & $19.5$ & $82.9$ & $18.0$ & $16.1$ & $39.5$ \\
     & \cellcolor{gray!10}Ours & \cellcolor{gray!10}$\mathbf{32.5}$ & \cellcolor{gray!10}$\mathbf{83.6}$ & \cellcolor{gray!10}$\mathbf{25.3}$ & \cellcolor{gray!10}$36.2$ & \cellcolor{gray!10}$\mathbf{52.1}$ \\
    \midrule
    \multirow{4}{*}{50}
     & None (baseline)   & $19.1$ & $\mathbf{82.3}$ & $1.7$ & $29.3$ & $44.4$ \\
     & \cellcolor{gray!10}DatasetDiff. & \cellcolor{gray!10}$9.1$ & \cellcolor{gray!10}$77.0$ & \cellcolor{gray!10}$1.3$ & \cellcolor{gray!10}$2.4$ & \cellcolor{gray!10}$19.0$ \\
     & DatasetDM         & $16.6$ & $81.2$ & $3.2$ & $26.3$ & $47.8$ \\
     & \cellcolor{gray!10}Ours & \cellcolor{gray!10}$\mathbf{22.1}$ & \cellcolor{gray!10}$82.1$ & \cellcolor{gray!10}$\mathbf{9.2}$ & \cellcolor{gray!10}$\mathbf{31.5}$ & \cellcolor{gray!10}$\mathbf{49.8}$ \\
    \bottomrule
    \end{tabular}
    \caption{Per-class IoU for selected VOC classes, with 20,000 synthetic images. Bkg.: background. mIoU is averaged over all classes and matches \cref{tab:main}. Mean over five seeds; best result per setting in bold.}
    \label{tab:per_class_voc}
    \end{minipage}
    \hfill
    \begin{minipage}[t]{0.48\textwidth}
    \centering
    \tblcapwidth
    \begin{tabular}{clccccc}
    \multicolumn{7}{c}{\textbf{Wood} \cite{kodytek_large-scale_2022}} \\
    \toprule
    \#Real & Augmentation & mIoU & Bkg. & L. knot & D. knot & Crack \\
    \midrule
    \multirow{4}{*}{500}
     & None (baseline)   & $34.5$ & $\mathbf{99.3}$ & $36.9$ & $46.4$ & $35.5$ \\
     & \cellcolor{gray!10}DatasetDiff. & \cellcolor{gray!10}$26.1$ & \cellcolor{gray!10}$98.5$ & \cellcolor{gray!10}$31.6$ & \cellcolor{gray!10}$39.6$ & \cellcolor{gray!10}$15.0$ \\
     & DatasetDM         & $35.4$ & $\mathbf{99.3}$ & $\mathbf{42.2}$ & $42.9$ & $35.9$ \\
     & \cellcolor{gray!10}Ours & \cellcolor{gray!10}$\mathbf{38.9}$ & \cellcolor{gray!10}$99.2$ & \cellcolor{gray!10}$41.3$ & \cellcolor{gray!10}$\mathbf{51.0}$ & \cellcolor{gray!10}$\mathbf{39.4}$ \\
    \midrule
    \multirow{4}{*}{250}
     & None (baseline)   & $30.3$ & $\mathbf{99.3}$ & $32.6$ & $34.5$ & $32.5$ \\
     & \cellcolor{gray!10}DatasetDiff. & \cellcolor{gray!10}$23.7$ & \cellcolor{gray!10}$98.6$ & \cellcolor{gray!10}$30.3$ & \cellcolor{gray!10}$33.1$ & \cellcolor{gray!10}$22.0$ \\
     & DatasetDM         & $31.9$ & $\mathbf{99.3}$ & $36.1$ & $38.5$ & $41.0$ \\
     & \cellcolor{gray!10}Ours & \cellcolor{gray!10}$\mathbf{36.5}$ & \cellcolor{gray!10}$\mathbf{99.3}$ & \cellcolor{gray!10}$\mathbf{40.9}$ & \cellcolor{gray!10}$\mathbf{45.8}$ & \cellcolor{gray!10}$\mathbf{41.9}$ \\
    \midrule
    \multirow{4}{*}{100}
     & None (baseline)   & $24.2$ & $99.1$ & $26.5$ & $22.0$ & $16.2$ \\
     & \cellcolor{gray!10}DatasetDiff. & \cellcolor{gray!10}$18.3$ & \cellcolor{gray!10}$96.9$ & \cellcolor{gray!10}$21.5$ & \cellcolor{gray!10}$23.3$ & \cellcolor{gray!10}$7.7$ \\
     & DatasetDM         & $28.3$ & $\mathbf{99.3}$ & $\mathbf{36.8}$ & $27.3$ & $\mathbf{28.0}$ \\
     & \cellcolor{gray!10}Ours & \cellcolor{gray!10}$\mathbf{31.0}$ & \cellcolor{gray!10}$99.0$ & \cellcolor{gray!10}$33.8$ & \cellcolor{gray!10}$\mathbf{42.0}$ & \cellcolor{gray!10}$16.3$ \\
    \midrule
    \multirow{4}{*}{50}
     & None (baseline)   & $21.5$ & $99.1$ & $22.1$ & $22.5$ & $10.9$ \\
     & \cellcolor{gray!10}DatasetDiff. & \cellcolor{gray!10}$18.8$ & \cellcolor{gray!10}$96.7$ & \cellcolor{gray!10}$19.0$ & \cellcolor{gray!10}$21.5$ & \cellcolor{gray!10}$5.0$ \\
     & DatasetDM         & $24.8$ & $\mathbf{99.2}$ & $29.4$ & $25.9$ & $20.9$ \\
     & \cellcolor{gray!10}Ours & \cellcolor{gray!10}$\mathbf{28.9}$ & \cellcolor{gray!10}$99.1$ & \cellcolor{gray!10}$\mathbf{31.5}$ & \cellcolor{gray!10}$\mathbf{33.3}$ & \cellcolor{gray!10}$\mathbf{26.8}$ \\
    \bottomrule
    \end{tabular}
    \caption{Per-class IoU for selected Wood classes, with 20,000 synthetic images. Bkg.: background; L. knot: live knot; D. knot: dead knot. mIoU is averaged over all classes and matches \cref{tab:main}. Mean over five seeds; best result per setting in bold.}
    \label{tab:per_class_wood}
    \end{minipage}
\end{table*}

\begin{figure*}[pos=b]
\centering
\begin{tabular}{cccc}
\includegraphics[width=0.23\textwidth,height=0.23\textwidth]{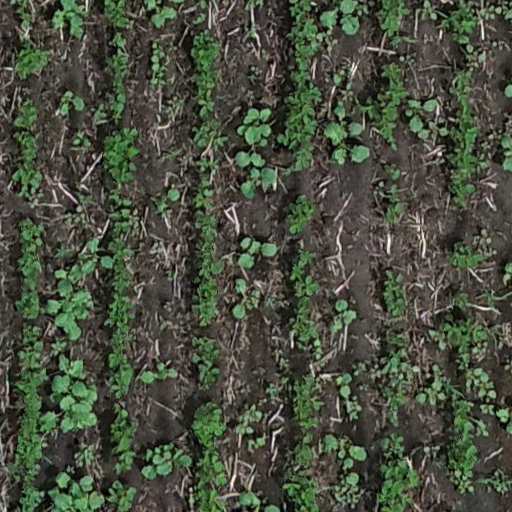} &
\includegraphics[width=0.23\textwidth,height=0.23\textwidth]{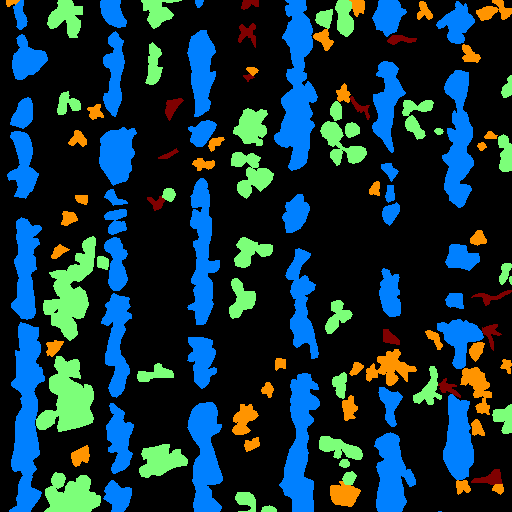} &
\includegraphics[width=0.23\textwidth,height=0.23\textwidth]{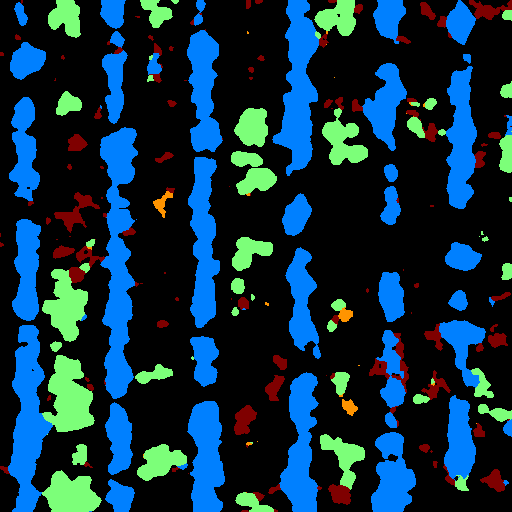} &
\includegraphics[width=0.23\textwidth,height=0.23\textwidth]{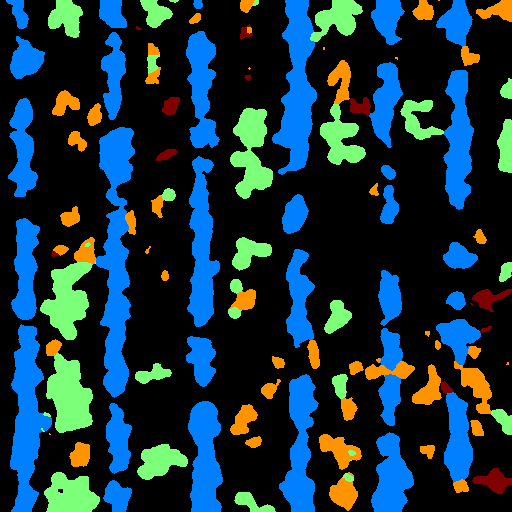} \\

\small Input &
\small Ground Truth &
\small Soybean-25 &
\small Aug. Soybean-25 \\[0.5em]

\includegraphics[width=0.23\textwidth,height=0.23\textwidth]{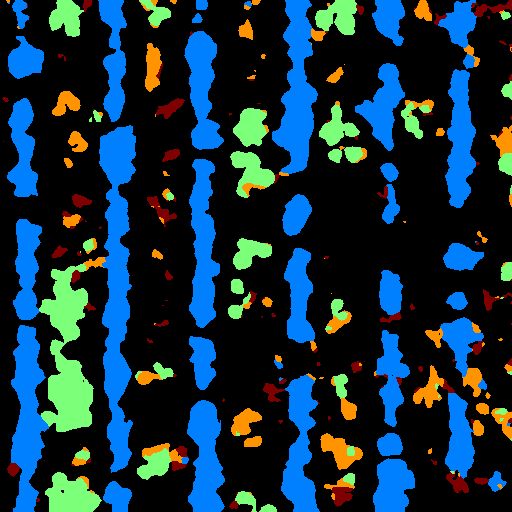} &
\includegraphics[width=0.23\textwidth,height=0.23\textwidth]{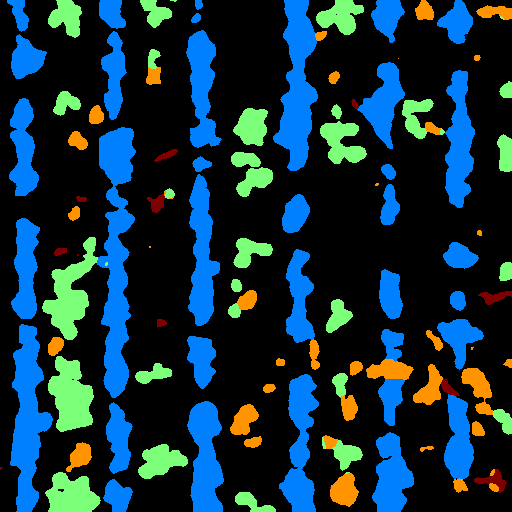} &
\includegraphics[width=0.23\textwidth,height=0.23\textwidth]{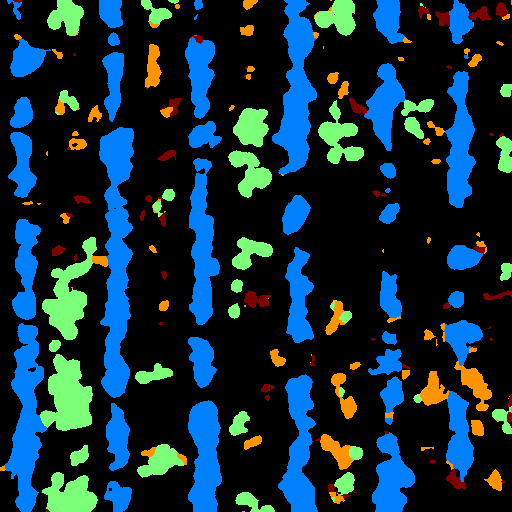} &
\includegraphics[width=0.23\textwidth,height=0.23\textwidth]{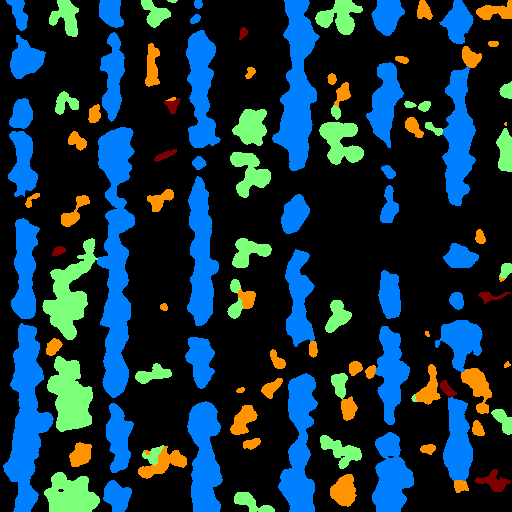} \\

\small Soybean-50 &
\small Aug. Soybean-50 &
\small Soybean-86 &
\small Aug. Soybean-86

\end{tabular}
\caption{Segmentation predictions on a Soybean test tile from Mask2Former models trained with and without the proposed augmentation, compared to the input and ground truth. Soybean-\(N\): trained on \(N\) real annotations only; Aug.: trained with 20,000 additional synthetic images. Classes are background (black), soybean (blue), canola (green), wheat/grassy weeds (red), and broadleaf weeds (orange).}
\label{fig:ag_downstream_segmentation}
\end{figure*}

\Cref{tab:per_class_soybean} reports per-class IoU on Soybean. The proposed method achieves the best IoU for every class in every setting. Background IoU improves by only $3.0$--$3.5$ points, indicating that unaugmented models already separate plants from soil reasonably well but struggle to distinguish plant classes. The largest gains occur for broadleaf weeds, the most underrepresented class, which improves by $19.6$, $21.5$, and $19.3$ points on Soybean-86, Soybean-50, and Soybean-25, respectively. This improvement is visible in the downstream predictions in \cref{fig:ag_downstream_segmentation}. Wheat/grassy weeds also improve substantially, most notably on Soybean-25 ($47.3$ to $65.0$). DatasetDM's gains on broadleaf weeds are considerably smaller, consistent with its bias toward common classes. Since the layout conditions specify object classes explicitly, rare classes appear in the synthetic data at the frequency set by the condition generator, rather than being suppressed by the generative model's own class prior. In the Soybean case, this frequency is informed by expert knowledge.

\Cref{tab:per_class_voc,tab:per_class_wood} report per-class IoU for selected VOC and Wood classes. As with the Soybean experiments, background IoU changes little for the proposed method, so the mIoU gains come from object and defect classes. The largest relative gains occur for classes that are poorly segmented without augmentation, such as bicycle on VOC-50 ($1.7$ to $9.2$) and dead knot on Wood-100 ($22.0$ to $42.0$). The proposed method does not improve every class in every setting: on Wood-100, crack IoU is essentially unchanged ($16.2$ to $16.3$), whereas DatasetDM reaches $28.0$, and VOC-100 car IoU decreases from $38.7$ to $36.2$. 
Because the proposed method improves crack IoU on every other Wood split, including from $10.9$ to $26.8$ on Wood-50, this result does not reflect a consistent failure on cracks. Its cause is unclear, although thin, elongated objects such as cracks are poorly described by bounding boxes. DatasetDiffusion fails almost completely on VOC object classes (e.g., $0.0$ car IoU in three settings).

The benefit of adding synthetic data is dependent on the quality of the synthetic data. DatasetDiffusion \cite{nguyen_dataset_2023} reduces mIoU relative to the unaugmented baseline on every Wood and VOC split, and similarly, DatasetDM \cite{wu_datasetdm_2023} underperforms the baseline on all VOC settings. These methods often fail to generate requested objects and are highly prone to misclassifications, as seen in \cref{fig:model_comparison}. Such samples inject label noise that can outweigh their added diversity in mixed training. The proposed method avoids this failure by producing tighter object boundaries than DatasetDiffusion and more accurate class labels than either comparison method.

Under synthetic-only training, the gap versus prior methods widens substantially, as displayed in \cref{tab:synthonly}. DatasetDiffusion mIoU collapses on all three datasets. On VOC, DatasetDiffusion models in every setting and DatasetDM models on VOC-250 and VOC-100 predict only the background class, yielding an mIoU of $3.4$. DatasetDM nears the real-only baseline on Soybean, but falls well below it on Wood and VOC. Models trained on synthetic data from the proposed method generally achieve an mIoU near or greater than the real-only baseline. The exception on Wood is Wood-500, whose synthetic-only mIoU ($30.6$) falls below both its real-only baseline and the synthetic-only result for Wood-250 ($34.5$), despite a generative model trained on twice as many annotations; we do not currently have an explanation for this result. 
We hypothesize that the larger synthetic-only gap arises because, in mixed training, real images partly offset the frequent errors in the synthetic data generated by the comparison methods. When real samples are removed, those consistent inaccuracies become the training distribution. This is consistent with the qualitative failures in \cref{fig:model_comparison}. Remaining gaps relative to mixed training indicate that real annotations still provide a complementary signal that the proposed model does not fully reproduce.

\begin{table*}[pos=h]
    \centering
    \small
    \setlength{\tabcolsep}{4pt}
    \begin{tabular}{lccccc}
    \toprule
    Dataset & \#Real & Real-only & DatasetDiff. & DatasetDM & Ours  \\
    \midrule
    \multirow{3}{*}{Soybean \cite{gomroki_cwrepvit-net_2025}}
        & 86 & $63.0{\pm}0.7$ & $14.9{\pm}5.9$ & $57.7{\pm}5.8$ & $\mathbf{64.9{\pm}0.4}$ \\
        & \cellcolor{gray!10}50 & \cellcolor{gray!10}$59.7{\pm}0.9$ & \cellcolor{gray!10}$14.9{\pm}5.9$ & \cellcolor{gray!10}$60.1{\pm}2.2$ & \cellcolor{gray!10}$\mathbf{63.4{\pm}0.8}$ \\
        & 25 & $54.7{\pm}1.0$ & $14.9{\pm}5.9$ & $54.7{\pm}1.6$ & $\mathbf{62.2{\pm}1.1}$ \\
    \midrule
    \multirow{4}{*}{Wood \cite{kodytek_large-scale_2022}}
        & \cellcolor{gray!10}500 & \cellcolor{gray!10}$34.5{\pm}2.1$ & \cellcolor{gray!10}$4.9{\pm}2.9$ & \cellcolor{gray!10}$16.2{\pm}2.6$ & \cellcolor{gray!10}$\mathbf{30.6{\pm}1.2}$ \\
        & 250 & $30.3{\pm}1.0$ & $4.9{\pm}2.9$ & $16.4{\pm}2.4$ & $\mathbf{34.5{\pm}0.5}$ \\
        & \cellcolor{gray!10}100 & \cellcolor{gray!10}$24.2{\pm}1.2$ & \cellcolor{gray!10}$4.9{\pm}2.9$ & \cellcolor{gray!10}$15.2{\pm}1.8$ & \cellcolor{gray!10}$\mathbf{27.8{\pm}1.4}$ \\
        & 50 & $21.5{\pm}0.9$ & $4.9{\pm}2.9$ & $12.5{\pm}0.4$ & $\mathbf{24.9{\pm}1.6}$ \\
    \midrule
    \multirow{4}{*}{VOC \cite{everingham2010pascal}}
        & \cellcolor{gray!10}500 & \cellcolor{gray!10}$42.0{\pm}4.6$ & \cellcolor{gray!10}$3.4{\pm}0.0$ & \cellcolor{gray!10}$9.0{\pm}1.8$ & \cellcolor{gray!10}$\mathbf{42.3{\pm}2.8}$ \\
        & 250 & $37.6{\pm}1.8$ & $3.4{\pm}0.0$ & $3.4{\pm}0.0$ & $\mathbf{36.0{\pm}2.9}$ \\
        & \cellcolor{gray!10}100 & \cellcolor{gray!10}$29.3{\pm}2.7$ & \cellcolor{gray!10}$3.4{\pm}0.0$ & \cellcolor{gray!10}$3.4{\pm}0.0$ & \cellcolor{gray!10}$\mathbf{25.6{\pm}2.8}$ \\
        & 50 & $19.1{\pm}1.8$ & $3.4{\pm}0.0$ & $5.7{\pm}0.9$ & $\mathbf{20.8{\pm}1.6}$ \\
    \bottomrule
    \end{tabular}
    \caption{Synthetic-only downstream mIoU (mean$\pm$std.\ over five seeds) for models trained on 20,000 synthetic images from each method. Real-only, trained on the \#Real annotated images alone, is included as a reference. DatasetDiffusion \cite{nguyen_dataset_2023} does not require masks to train, and therefore mIoUs are identical across dataset sizes. An mIoU of $3.4$ corresponds to predicting only the background class. Best synthetic-only result per row in bold.}
    \label{tab:synthonly}
\end{table*}

\subsection{Effect of Synthetic Quantity}

\begin{figure*}[pos=t]
  \centering
  \begin{subfigure}[t]{0.47\textwidth}
    \centering
    \includegraphics[width=\linewidth]{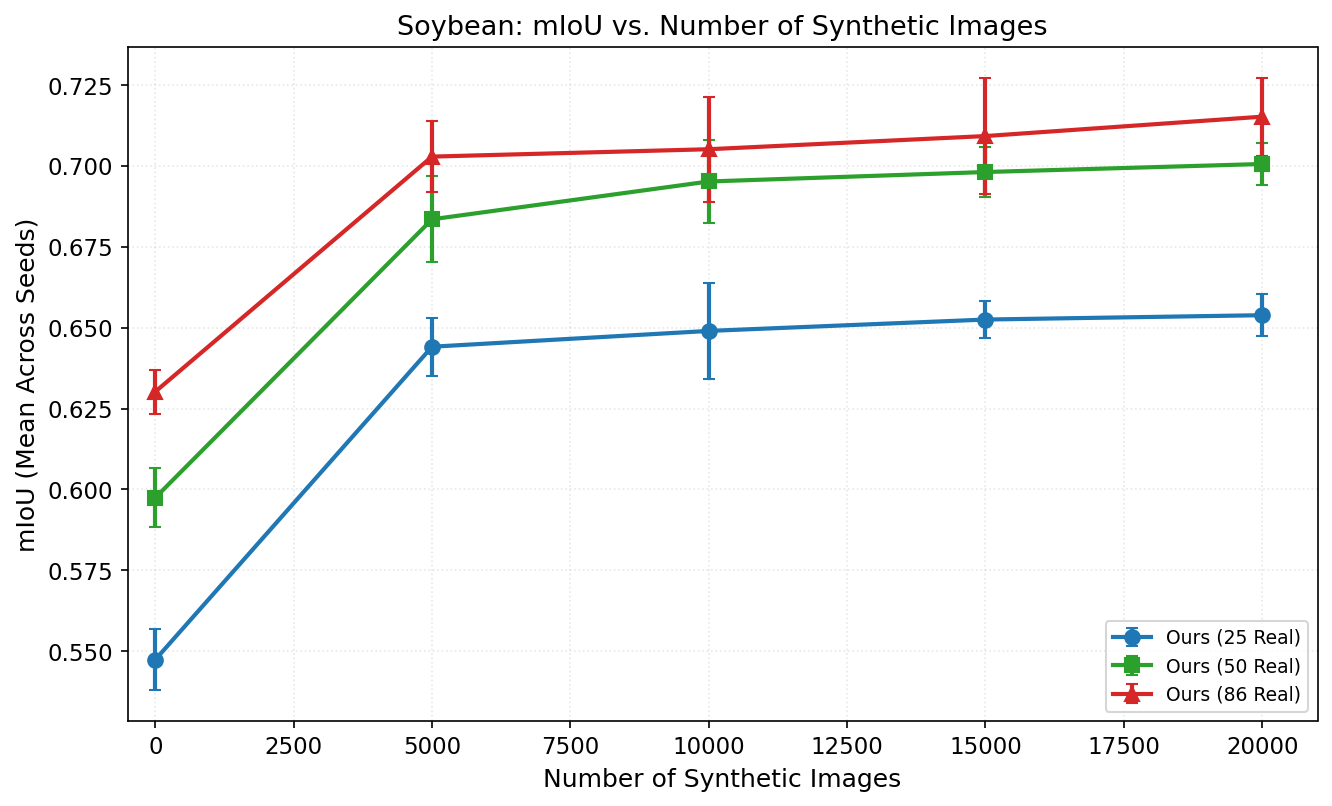}
    \caption{Soybean \cite{gomroki_cwrepvit-net_2025}}
  \end{subfigure}\hfill
  \begin{subfigure}[t]{0.47\textwidth}
    \centering
    \includegraphics[width=\linewidth]{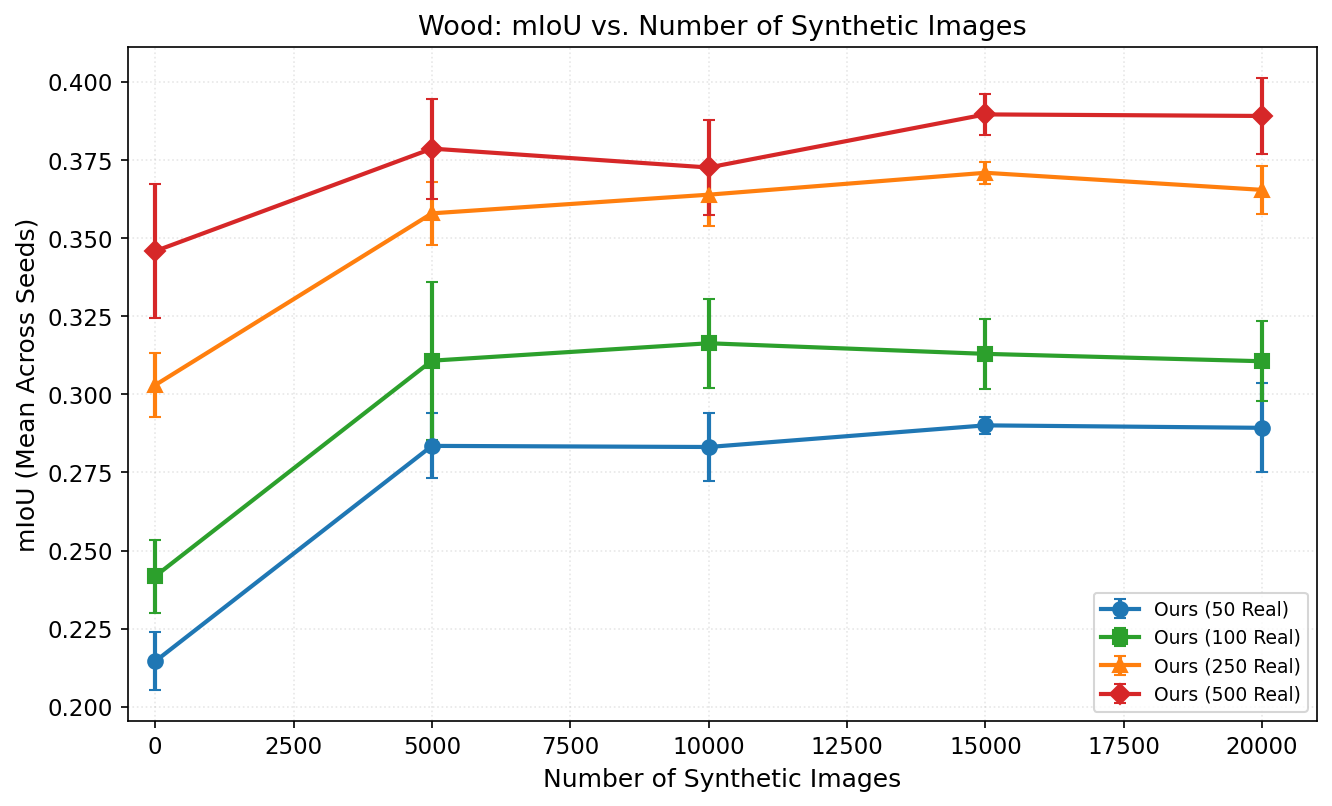}
    \caption{Wood \cite{kodytek_large-scale_2022}}
  \end{subfigure}

  \vspace{0.75em}

  \begin{subfigure}[t]{0.47\textwidth}
    \centering
    \includegraphics[width=\linewidth]{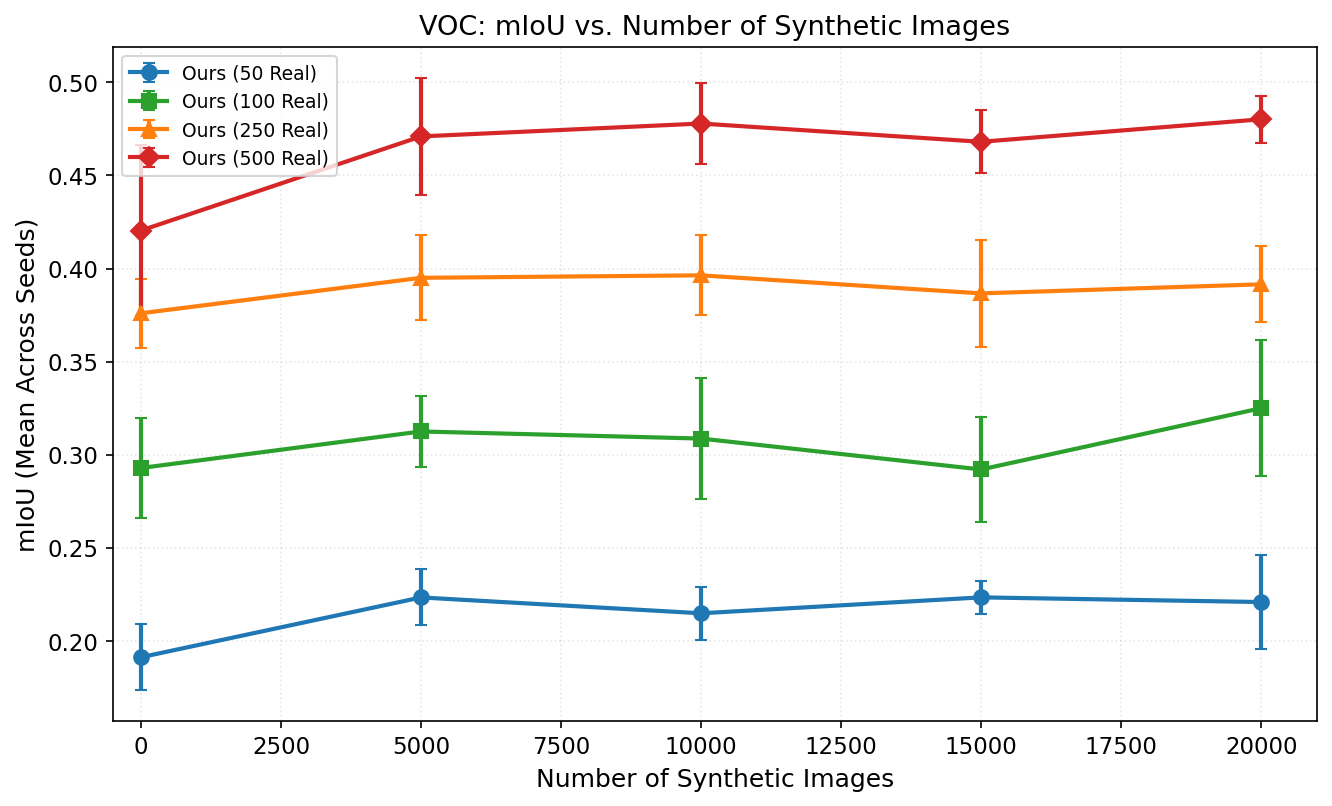}
    \caption{VOC \cite{everingham2010pascal}}
  \end{subfigure}

  \caption{Downstream mIoU versus number of synthetic training images for the proposed method on (a)~Soybean \cite{gomroki_cwrepvit-net_2025}, (b)~Wood \cite{kodytek_large-scale_2022}, and (c)~VOC \cite{everingham2010pascal}. Each curve corresponds to one real-data setting; points show the mean over five seeds and error bars the standard deviation. The majority of the mIoU gain occurs in the first 5,000 additional synthetic samples.}
  \label{fig:size}
\end{figure*}

Generating synthetic data incurs a non-trivial computational cost, so the number of generated samples is a practical hyperparameter rather than a quantity that should be maximized by default. \Cref{fig:size} plots mIoU against synthetic dataset size for every real-data setting of Soybean, Wood, and VOC. Across all three datasets, the majority of the improvement occurs when the first 5,000 synthetic samples are added; further increases produce only minor additional gains. Curves for larger real splits remain above those for smaller splits, and extra synthetic samples do not close that gap. Thus, while augmentation with fewer annotations can surpass an unaugmented model trained with more annotations on Soybean and Wood, an augmented model with more annotations remains better still. Synthetic data of this quality therefore cannot fully substitute for additional real annotations, even though it reliably improves a given real split.

\begin{table}[pos=t]
    \centering
    \small
    \setlength{\tabcolsep}{3pt}
    
    \begin{tabular}{c l c c c}
    
    \toprule
    \textbf{Dataset} & \textbf{Augmentation} & \textbf{Lay.} & \textbf{R. Text} & \textbf{mIoU} \\
    \midrule
    
    \multirow{3}{*}{Soybean-86}
    & None (baseline)
    &
    &
    & $63.0 \pm 0.7$ \\
    & \cellcolor{gray!10}Ours (ablated)
    & \cellcolor{gray!10}
    & \cellcolor{gray!10}
    & \cellcolor{gray!10}$68.6 \pm 3.4$ \\
    & Ours
    & $\checkmark$
    &
    & $\mathbf{71.5 \pm 1.2}$ \\
    
    \midrule
    
    \multirow{4}{*}{Wood-500}
    & \cellcolor{gray!10}None (baseline)
    & \cellcolor{gray!10}
    & \cellcolor{gray!10}
    & \cellcolor{gray!10}$34.5 \pm 2.1$ \\
    & Ours (ablated)
    &
    &
    & $26.7 \pm 4.4$ \\
    & \cellcolor{gray!10}Ours (ablated)
    & \cellcolor{gray!10}$\checkmark$
    & \cellcolor{gray!10}
    & \cellcolor{gray!10}$36.4 \pm 0.9$ \\
    & Ours
    & $\checkmark$
    & $\checkmark$
    & $\mathbf{38.9 \pm 1.2}$ \\

    \midrule

    \multirow{4}{*}{VOC-500}
    & \cellcolor{gray!10}None (baseline)
    & \cellcolor{gray!10}
    & \cellcolor{gray!10}
    & \cellcolor{gray!10}$42.0 \pm 4.6$ \\
    & Ours (ablated)
    & 
    &
    & $39.8 \pm 5.0$ \\
    & \cellcolor{gray!10}Ours (ablated)
    & \cellcolor{gray!10}$\checkmark$
    & \cellcolor{gray!10}
    & \cellcolor{gray!10}$44.1 \pm 3.0$ \\
    & Ours
    & $\checkmark$
    & $\checkmark$
    & $\mathbf{48.0 \pm 1.3}$ \\
    
    \bottomrule
    \end{tabular}
    
    \caption{Downstream mIoU (mean$\pm$std.\ over five seeds) for our proposed model and ablations of the layout condition (Lay.) and regional text (R. Text), each with 20,000 synthetic images. The scribble conditions used for the Soybean experiments do not readily support regional text conditions. Best results are in bold.}
    \label{tab:generic_ablation_results}
\end{table}

\subsection{Ablation Study}
\label{sec:ablation}

\Cref{fig:model_comparison} compares the proposed model with a fully ablated variant that generates image--mask pairs from a global caption alone. Without spatial control, the ablated model often fails to produce the requested objects, and segmentation masks often spill into neighboring regions. Given the same prompt and a corresponding layout condition, the proposed model generally generates the specified objects in the specified locations with tighter mask boundaries. 
We hypothesize that the difference in generated mask quality arises from the mask stream attending to the spatially aligned and similarly represented layout condition tokens, which are unavailable in the fully ablated architecture.

\Cref{tab:generic_ablation_results} reports downstream mIoU for ablated variants. Soybean uses a single ablation because scribble-based layout conditions do not readily support regional text conditioning. Wood and VOC use bounding boxes, and therefore regional text conditions, so we evaluate both a regional text ablation and a fully ablated model. On Soybean-86, the no-layout ablation already improves substantially over the unaugmented baseline ($68.6$ versus $63.0$), indicating that joint image--mask generation with the transformer backbone is beneficial even without spatial control. Adding layout conditions further increases mIoU by $2.9$ points and reduces the standard deviation across seeds from $3.4$ to $1.2$. For Wood-500 and VOC-500, removing both layout and regional text can harm mixed training relative to using no synthetic data: fully ablated Wood data drops mIoU from $34.5$ to $26.7$, and fully ablated VOC data drops it from $42.0$ to $39.8$. The regional text ablation slightly exceeds the unaugmented baseline, and adding regional text then surpasses the baseline by a larger margin. These results suggest that spatial conditioning provides a measurable benefit to downstream segmentation performance.

Qualitatively, the layout-only variant (without regional text) exhibits two recurring failure modes. First, it sometimes generates an object that is semantically similar to, but different from, the class requested by the layout. Second, it often produces segmentation masks that nearly copy the bounding boxes of the layout condition, regardless of whether the generated object fills the box. Both failures are consistent with the layout condition carrying class identity only through manually assigned RGB colors, without pretrained semantics. Regional text supplies those semantics through the pretrained text encoder.

\section{Discussion}
\label{sec:discussion}

\paragraph{When is layout-conditioned joint generation most effective?}
Although the proposed method improves mIoU in every setting, the size of the improvement depends strongly on the dataset. Gains are generally largest on Soybean, intermediate on Wood, and smallest on VOC (\cref{tab:main}). Soybean has the fewest classes, the most homogeneous imagery, and the most rigid spatial structure, as crops are seeded in rows and most classes appear in most tiles. The generative model therefore observes many instances of each class during training, and a simple rule-based generator can produce diverse yet plausible layouts. VOC sits at the opposite end: it has more classes, so each class is observed less often during generative training; its object arrangements follow semantic rather than geometric regularities, which limits us to the less diverse condition re-use strategy; and its classes are visually heterogeneous (for example, very different-looking instances of the same vehicle class), making the relationship between a class color in the layout and the generated object harder to learn. We therefore expect the method to be most useful for datasets with a moderate number of classes, homogeneous imagery, and regular or repeating object structure, which describes many agricultural, industrial inspection, and remote sensing tasks.

\paragraph{Why does layout conditioning help?}
We hypothesize two complementary mechanisms. First, the layout condition allows the generative process to commit to the class and structure of each object from the earliest denoising steps, rather than gradually resolving which object appears in each location. This reduces mixing of visual features between visually similar classes, such as crops and weeds, which we observe in the comparison methods and in the fully ablated model (\cref{fig:model_comparison}). Second, the representations of layout conditions and segmentation masks are highly similar and share identical positional embeddings, and consequently the segmentation stream learns to use spatially aligned layout tokens as strong hints for both class and extent. For generic domains such as VOC, a pretrained FLUX.1-dev model already renders individual objects with high fidelity, so we expect the second mechanism, improved mask accuracy, to account for most of the benefit. Consistent with this view, removing all spatial conditioning on Wood and VOC produces masks that spill into neighboring regions and reduces downstream mIoU below the unaugmented baseline (\cref{tab:generic_ablation_results}).

\paragraph{Practical implications.}
Low-data splits of generic benchmarks such as VOC are an artificial setting because large annotated datasets already exist for these domains; VOC is included as a dataset to evaluate whether the method generalizes beyond homogeneous, domain-specific imagery to generic imagery resembling the backbone's pretraining data. The practically relevant setting is a specialized domain in which a practitioner is limited by their ability to annotate their own data due to the lack of existing annotated data and the domain knowledge required for annotation. Our proposed method suits this setting: it uses unannotated images during generative training, it requires only tens to hundreds of annotations, and in the domain-specific datasets it matches or exceeds unaugmented models trained with two to more than three times as many annotations. Because most of the downstream gain is obtained with the first 5,000 synthetic samples (\cref{fig:size}), the generation budget can be kept modest.

\paragraph{Limitations.}
Several limitations remain. First, layouts and masks are encoded as RGB images in the pretrained image VAE. This representation carries no class semantics, so classes with similar assigned colors may be treated as related, and class identity must be learned entirely from limited annotated data. 
Second, the approach relies on a 12B-parameter backbone with a non-commercial license; although LoRA keeps adaptation affordable, training and sampling remain more expensive than for Stable Diffusion-based methods. Third, output quality degrades at the smallest annotation counts: at VOC-50, for instance, requested objects are occasionally replaced with semantically related ones, and on Wood-50, generated instances of the missing knot class can resemble live knots rather than the holes seen in real data. Additionally, the generated masks are imperfect; this is most visible in the Soybean experiments, where individual pixels near plant boundaries are sometimes misclassified. The method is also not designed for zero-shot generation of classes absent from the annotated training data. 

Our evaluation also has limitations. We use a single downstream architecture and, on Soybean and Wood, train it from random initialization; pretrained models may benefit less from augmentation. The comparison methods use a different generative backbone, so we do not separate its effect from that of joint generation, and we do not compare against mask-conditioned generation or semi-supervised segmentation. Finally, our ablations cover only the largest annotated split of each dataset, and the Soybean test set contains only nine tiles from a single field.

\paragraph{Future work.}
A learned class encoder, such as a discrete VQ-VAE \cite{van2017neural} trained on segmentation masks, could replace the RGB encoding and give the layout and mask modalities a semantically meaningful latent space; aligning this space with the image or text latents of the same class could further strengthen correspondence across modalities. Replacing class-indexed layouts and masks with class-agnostic, instance-based encodings, combined with regional text conditioning, could leverage the backbone's generic pretraining to enable zero-shot generation of masks for classes unseen in the annotated data.

\section{Conclusion}
\label{sec:conclusion}

This work presented a layout-conditioned joint image--mask generation framework for deep generative semantic segmentation dataset augmentation. We extend a pretrained MMDiT with additional streams for spatial conditions and jointly generated masks, keep the adaptation parameter-efficient, omit unused streams so that unannotated samples can still be used in training, and automate layout and prompt construction. Downstream segmentation models outperform unaugmented training and all comparison methods, with the largest gains in the most annotation-scarce, domain-specific splits, where augmented models match or exceed unaugmented models trained with two to more than three times as many annotations. Most of the mIoU gain appears within the first 5,000 synthetic samples, and additional synthetic samples only improve downstream performance by small increments. Synthetic-only training matches or exceeds the real-only baseline in most settings, but a mix of synthetic and real data leads to the best results. Overall, this work demonstrates that layout-conditioned joint generation is a practical and promising direction for deep generative segmentation dataset augmentation, particularly in specialized domains where annotation is expensive.

\section*{Data availability}
The Wood \cite{kodytek_large-scale_2022} and PASCAL VOC \cite{everingham2010pascal} datasets are publicly available. The Soybean dataset \cite{gomroki_cwrepvit-net_2025} was collected by the Department of Plant Science, University of Manitoba, and is available from the corresponding author upon reasonable request.

\section*{Declaration of generative AI and AI-assisted technologies in the manuscript preparation process}
During the preparation of this work the authors used Claude (Anthropic) in order to edit the manuscript for language, clarity, and consistency. After using this tool, the authors reviewed and edited the content as needed and take full responsibility for the content of the published article.

\section*{Acknowledgements}
This research was supported by NSERC Discovery Grant RGPIN-2018-04088, NSERC CREATE Grant 575456-2023, and NSERC Alliance ALLRP 581253-22 (supported by the Western Grains Research Foundation, the Manitoba Canola Growers Association, the Manitoba Crop Alliance, and the Manitoba Pulse and Soybean Growers). The work was also supported by an NSERC CGS-M scholarship and a University of Manitoba Research Completion Scholarship. The computational resources were provided in part by the University of Manitoba Grex High Performance Computing Centre (RRID: SCR\_026342) and the Digital Research Alliance of Canada. The funders had no role in the study design, data collection and analysis, interpretation of results, writing of the manuscript, or the decision to submit the article for publication.

The authors thank Masoomeh Gomroki and the members of the TerraByte Digital Agriculture Research Group for their feedback on the methodology and results throughout the course of this research.

\bibliographystyle{plainnat}
\bibliography{main}

\end{document}